\documentclass{article}  

\PassOptionsToPackage{numbers, compress}{natbib}  

\usepackage{float}  

\usepackage[main, final]{neurips_2026}

\usepackage[utf8]{inputenc} 
\usepackage[T1]{fontenc}    
\usepackage{hyperref}       
\usepackage{url}            
\usepackage{booktabs}       
\usepackage{amsfonts}       
\usepackage{nicefrac}       
\usepackage{microtype}      
\usepackage{xcolor}         
\usepackage{amsmath}
\usepackage{graphicx}   
\usepackage{pifont}
\usepackage{MnSymbol}
\usepackage{subfigure}

\usepackage{caption} 
\usepackage{changes}
\usepackage{comment}
\usepackage{enumitem}
\newcommand{\meanstd}[2]{$#1_{\pm #2}$}
\newcommand{\meanstdbest}[2]{{\boldmath$#1_{\pm #2}$}}
\title{Surya 2.0: Beyond 3 Million Tokens - A Multimodal Foundation Model for Full Resolution Heliophysics}

\author{%
  Sujit Roy$^{1,2,*}$ \And
  Johannes Schmude$^{3,*}$ \And
  Ata Akbari Asanjan$^{4,2,*}$ \And
  Thorsten Kurth$^{5,*}$ \And
  Rohit Lal$^{1,2,*}$ \And
  Kshitiz Mandal$^{1,2}$ \And
  Vishal Gaur$^{1,2}$ \And
  Harris Abdul Majid$^{6}$ \And
  Nikolaos Dionelis$^{1,2}$ \And
  Berkay Aydin$^{7}$ \And
  Himanshu Patil$^{1,2}$ \And
  Andr\'es Mu\~noz-Jaramillo$^{8}$ \And
  Campbell Watson$^{3}$ \And
  Juan Bernabe-Moreno$^{3}$ \And
  Manil Maskey$^{2}$ \And
  Rahul Ramachandran$^{2}$
  \AND
  \normalfont\small $^{1}$Earth System Science Center, University of Alabama in Huntsville, AL, USA \\  
  \small $^{2}$IMPACT, Office of Data Science and Informatics (ODSI)/NASA MSFC   \\ 
  \small $^{3}$IBM Research  \quad $^{5}$NVIDIA Corporation, Santa Clara, CA, USA \\
  \small $^{4}$Research Institute for Advanced Computer Science, Universities Space Research Association, USA\\ \small (work done with IMPACT, ODSI, NASA MSFC)\\
  \small $^{6}$The University of Edinburgh \quad $^{7}$Georgia State University, Atlanta, GA, USA \quad $^{8}$Southwest Research Institute,\\ \small Boulder, CO, USA \\[1ex]
  \small $^{*}$Equal contribution. \\ \quad Correspondence: \texttt{sujit.roy@nasa.gov}
}

\begin{document}                                                     

\maketitle

\begin{abstract}      

Context length remains a fundamental bottleneck for vision foundation models operating on high-resolution imagery. Current architectures rarely exceed 1M tokens, forcing practitioners to downsample inputs at the cost of fine-grained spatial information. This limitation is particularly acute in heliophysics, where satellite instruments record full-disk solar observations at native $4096 \times 4096$ resolution across $13$ channels, and downsampling discards the small-scale magnetic structures and localized dynamics critical to understanding solar phenomena. In this work, we present the first vision foundation model for heliophysics trained at native 4K resolution on approximately $15$ years of multimodal solar data ($257$ TB) spanning eight extreme ultraviolet channels and five magnetic field and velocity products from the Solar Dynamics Observatory (SDO). We adapt MultiMAE with a dual-view formulation: $25\%$ of tokens are observed directly, while the remaining $75\%$ are replaced with fixed Gaussian random Fourier projections that act as structured non-invertible frequency views of the masked content. Using two-way parallelism with FP8 mixed precision, we scale the attended sequence to $>3$ million tokens at $8 \times 8$ patch size, a $3\times$ advance over prior work, and demonstrate strong scaling efficiency up to $1024$ GPUs across five hardware configurations (pretraining itself uses $128$ GPUs), with an architecture capable of processing sequences exceeding $10$M tokens. The learned representations achieve strong zero-shot reconstruction across masking ratios up to $90\%$ and full missing-modality scenarios. On four SuryaBench downstream tasks (active region segmentation, flare forecasting, EVE irradiance, and solar wind) with a frozen encoder, one input channel and $10\%$ of the labels, we achieve the best mean on every metric against existing baselines. Code available at \url{https://github.com/NASA-IMPACT/Surya-2.0}
\end{abstract} 

\section{Introduction}  
\label{sec:introduction}

The Sun is a highly complex  
dynamical system whose behavior is driven by the continuous emergence and evolution of magnetic flux. Solar activity directly governs heliospheric dynamics and drives the space weather conditions that impact Earth and near-Earth space. Extreme events such as solar flares and coronal mass ejections (CMEs) originate from localized   
fine-grained magnetic anomalies but yield far-reaching global consequences, ranging from disrupting satellite avionics and communication networks to threatening terrestrial power grids \cite{Schrijver2015}. Understanding and forecasting these phenomena requires modeling the Sun holistically. Therefore, models need to capture both the global context of the full solar disk and the fine-scale, cross-modal interactions among the various modalities representing multi-spectral observations \cite{Roy2025}.

Modern space-borne observatories, notably the Solar Dynamics Observatory (SDO) \cite{Pesneletal:2012}, capture these dynamics with unprecedented fidelity. SDO's Atmospheric Imaging Assembly (AIA) and Helioseismic and Magnetic Imager (HMI) instruments have accumulated more than 12 PB of synchronized 
multimodal imagery over past 15 years \cite{Roy2025}. This unprecedented volume of data provides an ideal substrate for deep learning methods to automatically discover hidden patterns, extract subtle signals from noisy observations \cite{YukunLuo2023, Asvestari2024}, and transform scientific analysis. However, extracting actionable physics from this scale of data remains a formidable computational and scientific challenge.

While recent foundation models \cite{Roy2025, Majid2025, Walsh2024} have successfully demonstrated the viability of representation learning on solar data, they remain fundamentally constrained by sequence length bottlenecks. As established in computer vision, small patch sizes are crucial for capturing fine-grained spatial details \cite{Wang2025, Nguyen2025, Dosovitskiy2021}. In the context of SDO, a single AIA pixel represents a $435 \times 435$ km region on the solar surface. Consequently, even the $16 \times 16$ patches utilized in recent state-of-the-art models correspond to massive $6{,}960 \times 6{,}960$ km regions. This coarse spatial granularity physically limits a model's ability to represent the small-scale magnetic structures, fine-grained loops, and localized topological dynamics that act as precursors to major solar phenomena. Furthermore, to cope with memory limits, current models often conflate modalities by treating all 13 observational channels as a single stacked tensor. This prevents flexible per-channel downstream analysis and forces a monolithic inference process. The scientifically motivated approach is to treat each channel as an independent 
high-resolution modality to preserve exact spatial granularity. However, modeling 13 independent channels natively at an $8 \times 8$ patch size scales the required context window to over 3 million tokens, which is a sequence length regime previously inaccessible to vision architectures.  

Furthermore, scaling the architecture is only half of the challenge; the model must also be equipped with a pretraining objective capable of extracting physically meaningful representations from such massive   
data. Standard masked autoencoding frameworks, such as MultiMAE \cite{Bachmann2022}, drop masked tokens entirely. While computationally efficient, this approach deprives the encoder of dense gradient signals and relies heavily on low-frequency spatial interpolation, which fails to capture the intricate
cross-modal dependencies between magnetic fields and thermal plasma required in heliophysics.     

To overcome these limitations, we introduce Random Fourier Projection (RFP) into the MultiMAE framework. Instead of dropping tokens, we replace 75\% of them with a fixed non-invertible Gaussian Fourier projection that preserves coarse frequency structure, while impeding finer spatial detail. This creates a tighter and more physically meaningful information bottleneck that prevents trivial spatial interpolation, forcing the encoder to instead fuse heterogeneous views to learn robust cross-modal and cross-spatial representations.   

In this work, we present the first vision foundation model for heliophysics trained at native $4096 \times 4096$ resolution with a context window exceeding 3 million tokens. Our main contributions are:
\begin{itemize}[leftmargin=*] 
    \item \textbf{Integrating RFP in MultiMAE:} We integrate fixed random Gaussian Fourier projection into the MultiMAE framework. By replacing masked tokens with structured non-invertible frequency views, we force the encoder to learn cross-modal representations rather than relying on low-frequency interpolation. We validate this with an ablation study showing consistent gains over the standard pretraining MultiMAE architecture across all 13 modalities.   
    \item \textbf{Context Scaling:} Utilizing two-way model parallelism (feature and sequence) combined with FP8 mixed precision, we scale the patch size down to $8 \times 8$ pixels on native $4096 \times 4096$ imagery. By processing each of the 13 channels via independent adapters, our architecture successfully scales to large sequence lengths that exceed 3 million tokens.     
    \item \textbf{Large-Scale Pretraining:} We train on approximately 15 years of multimodal SDO data (257 TB), representing the largest heliophysics foundation model training to date in terms of resolution, context length, and data volume. We demonstrate high-fidelity reconstruction of inherently noisy HMI magnetograms and high robustness to complete sensor dropout. 
    \item\textbf{Label-Efficient Transfer on Four Downstream Tasks:} With a frozen encoder, a single AIA channel and $10\%$ of the training labels, we evaluate on four SuryaBench tasks and baselines. Our model attains the best mean on every metric, raising flare-forecasting TSS from $0.397$ to $0.557$, lowering EVE irradiance MAE by $19.9\%$, and improving AR segmentation Dice by $1.3$ points, while matching Surya on solar wind speed prediction.
\end{itemize}

\section{Related Work} \label{sec:background}

\textbf{Task-Specific Architectures.} Driven by the proliferation of high-resolution satellite observations, heliophysics has entered a heterogeneous big data era \cite{Roy2025,Nita24,Shen2024,Riggi2026}. Initial deep learning efforts in the field primarily focused on task-specific models tailored for localized problems such as solar image classification \cite{Armstrong2019},
event/object detection \cite{Kucuk2017, Baek2021, Guo2022, Gong2024}, image generation \cite{Rahman2020, Xu2020, Dash2022, Jarolim2025}, and various space weather forecasting tasks \cite{Upendran2020, Pandey2024, Wang2026,Yu2026}. However, managing the extreme memory requirements of full-resolution multi-modal solar rasters proved highly challenging for these conventional architectures. Consequently, many traditional approaches downsample images or restrict their analysis to small isolated patches of ARs    
\cite{Galvez2019,ValentinaSalvatelli2019,Pandey2024,Giger2023}. While effective for narrow tasks, this spatial reduction discards the crucial multiscale physics required to connect localized magnetic flux emergence with global coronal dynamics. By operating at native $4096 \times 4096$ resolution across the full solar disk, our approach preserves this essential multiscale physics without relying on spatial cropping.

\textbf{Early Foundation Models.} To address the limitations of task-specific training, recent research has shifted toward self-supervised learning and foundation models capable of learning generalized representations of solar behavior. Early models, such as SDO-FM \cite{Walsh2024} and Solaris \cite{Majid2025}, successfully demonstrated the viability of pretraining on solar observational data. These architectures typically rely on downscaled imagery, often operating at resolutions of $512 \times 512$ pixels, and restrict their inputs to a subset of AIA channels.     
As summarized in Appendix Table~\ref{tab:model_comparison}, this downsampling results in relatively short context lengths of under 10k tokens. While computationally efficient, operating at this reduced resolution prevents the model from resolving the fine-scale magnetic phenomena that govern broader solar activity, particularly when the critical vector magnetic fields provided by HMI are omitted.    
We bridge this gap by integrating all 13 (both AIA and HMI) channels as independent modalities, natively preserving the distinct physical pathways of each sensor.

\begin{figure*}[t]               
    \centering      
    \includegraphics[width=0.80\textwidth]{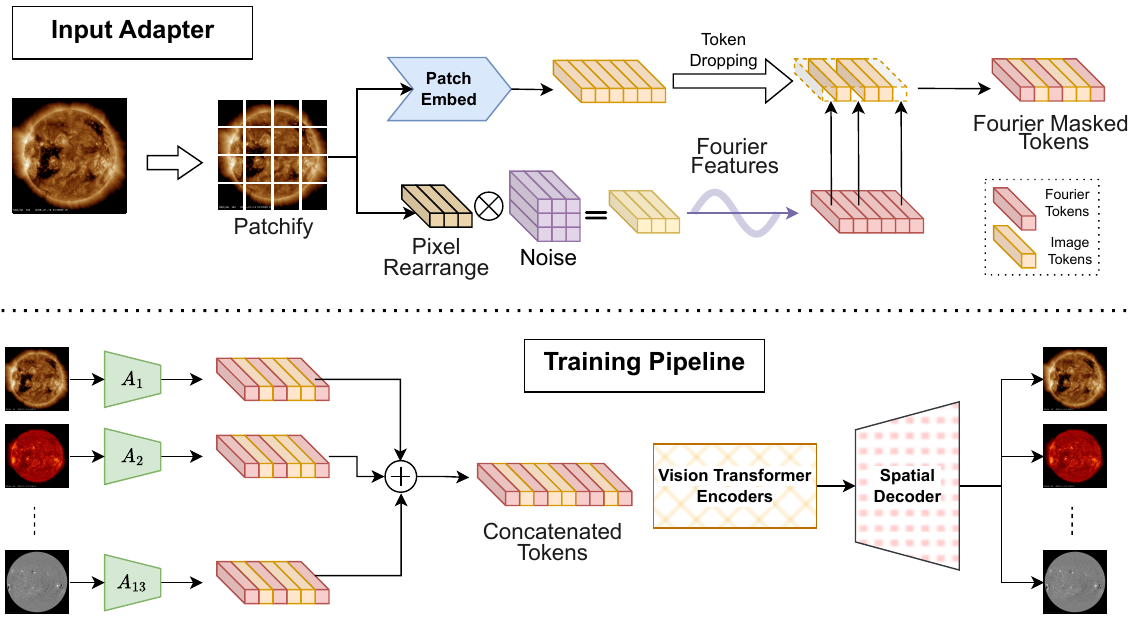} 
    \caption{Architecture of our multi-modal heliophysics foundation model. The input adapter processes a single time step and separates it into the $13$ sensor modalities. Each modality is independently patchified and mapped to token representations. A subset ($25\%$) of the tokens is retained directly, while the remaining $75\%$ are transformed using Gaussian random Fourier projection, resulting in tokens that are decorrelated from the original spatial content and act as structured noise views under our formulation. The visible and RFP-transformed tokens are then combined within each modality and jointly processed by a shared Vision Transformer (ViT) backbone. A unified decoder reconstructs all the $13$ modalities, SDO AIA and HMI, simultaneously from the shared latent representation.}   
    \label{-fig:architecture}            
\end{figure*}

\textbf{Native-Resolution Pretraining and Its Limits.} Advancing beyond downsampled architectures, Surya \cite{Roy2025,Roy2025b} introduced the first native-resolution foundation model for heliophysics. Operating at the full $4096 \times 4096$ scale, Surya utilizes a spectral transformer to process SDO AIA and HMI data. Crucially, Surya operates as an auto-regressive model, optimizing for next-time-step prediction to learn temporal dynamics. While forecasting is a valuable downstream application, an auto-regressive objective encourages the network to prioritize temporal continuity, often at the expense of resolving the intricate instantaneous physical dependencies between the different solar layers.     
Furthermore, to manage the computational load, Surya concatenates all 13 observational channels into a single combined input tensor. This design conflates instrument-specific characteristics, forces a monolithic inference process, and relies on coarse $16 \times 16$ patch sizes that blur massive $6{,}960 \times 6{,}960$ km regions, obscuring the fine-grained magnetic topologies that drive and characterize solar flares and CMEs.    
To rectify this, we push the patch size down to $8 \times 8$ pixels via two-way model parallelism and replace auto-regressive forecasting with a non-invertible RFP method that explicitly forces the synthesis of high-fidelity cross-modal features.     
Ultimately, by scaling the context window beyond 3.4 million tokens, and also by using our frequency-based RFP, our architecture extracts the instantaneous multiscale physics of the Sun without compromise.    

In summary, SDO-FM established SDO-scale pretraining at reduced resolution on AIA only, Surya reached native resolution with an autoregressive objective on a stacked 13-channel tensor, and our work adds native-resolution pretraining with each channel as an independent modality. Per-channel adapters are a usability requirement rather than a performance choice: most heliophysics analyses use one channel or a small subset, a stacked tensor makes channel availability all-or-nothing, and independent modalities enable the missing-modality evaluation of Sec.~\ref{sec:results}, which no prior heliophysics foundation model reports (Table~\ref{tab:model_comparison}).

\section{Methodology} 
\label{sec:method}      

\subsection{SDO data}\label{sec:maintextsdodata}  

We define a solar observation as a co-registered    
multi-channel snapshot from the two imaging instruments of SDO \cite{Pesneletal:2012, Roy2025b}:
(i) AIA,    
which captures extreme ultraviolet and ultraviolet photometric imagery of the solar atmosphere at distinct temperature regimes, and (ii) HMI,  
which measures photospheric vector magnetic fields and line-of-sight plasma velocities. Each observation is a tensor $X \in \mathbb{R}^{13 \times 4096 \times 4096}$, comprising 8 AIA channels (94, 131, 171, 193, 211, 304, 335, 1600~\AA) and 5 HMI channels ($B_{\mathrm{los}}$, $B_x$, $B_y$, $B_z$, $V_{\mathrm{los}}$) at native $0.6^{\prime\prime}$/pixel resolution (from AIA) with a standardized 12-minute cadence. For further details on data preprocessing and normalization, see Appendix~\ref{sec:dataset}.

\subsection{Architecture} \label{sec:architecturemodel}                                         

\textbf{Model overview.}     
Our multi-modal architecture
in Figure \ref{-fig:architecture}
learns cross-modal interactions through a shared Vision Transformer (ViT) backbone and per-modality reconstruction. 
The proposed model uses Random Fourier 
Projection (Section~\ref{sec:stage1}), and treats each 
of the $13$ SDO channels as an independent modality with 
per-channel input adapters, rather than combining them into a 
single tensor.

\noindent\textbf{Random Fourier Projection (RFP).} \label{sec:stage1}We train a model that 
learns spatial representations from single-frame solar imagery. The encoder is designed using a dual-view formulation, where each patch is observed through   
one of two complementary representations derived from the same underlying content. 
With reference to classical masked autoencoding (e.g., \cite{Bachmann2022,Madan2024,He2022}), 
we replace token dropping with a frequency-based noise alternative.  
MultiMAE \cite{Bachmann2022} is a multi-modal masked autoencoding framework that makes use of a reconstruction loss and learns cross-modal interactions among different modalities.  

One of our main contributions is the utilization of RFP
within this    
framework.  
Incorporating frequency-domain representations via spectral blocks or the Fourier transform \cite{Roy2025,Patro2025} applied to solar rasters enables the extraction of localized high-frequency components, sharp edges, and fine-grained structural details, while also revealing spatial coherence, anisotropy, multi-scale organization, and subtle morphological differences that are not easily distinguishable in the spatial domain alone \cite{Tancik2020}.

\textbf{Problem setup.}    
Let $x \in \mathbb{R}^{C \times H \times W}$ denote an input image.      
We partition $x$ into non-overlapping patches and flatten each patch into a vector $\mathbf{z}_i \in \mathbb{R}^{P_d}$,
where $i$ indexes spatial location. $P_d$ is the patch dimensionality. For each patch, we define two representations to map $\mathbf{z}_i$ into a shared embedding space $\mathbb{R}^D$.
The first is a learnable linear embedding,    
\begin{equation}    
\mathbf{e}_i^{\text{vis}} = \mathbf{z}_i E,
\qquad
E \in \mathbb{R}^{P_d \times D},
\end{equation}
which preserves fine-grained local information and supports accurate reconstruction. The second is a fixed nonlinear representation obtained via RFP, 
intended to provide a compressed and non-invertible view of the same patch content.  

To define the Fourier-based representation, we sample a random projection matrix,
\begin{equation}
B = [b_1, \ldots, b_m] \in \mathbb{R}^{P_d \times m}, \qquad b_j \sim \mathcal{N}(0, \sigma^{2} I),
\label{eq:rfp_matrix}
\end{equation}
once at initialization and keep it fixed throughout training.

Given a patch vector $\mathbf{z}_i$, we compute:  
\begin{equation}  
\mathbf{u}_i = \mathbf{z}_i B \in \mathbb{R}^{m},
\end{equation}
and define the Random Fourier representation:     
\begin{equation}  
\mathbf{e}_i^{\text{rfp}}
=
\phi(\mathbf{z}_i)
=
\left[
\sin(2\pi \mathbf{u}_i),
\;
\cos(2\pi \mathbf{u}_i)
\right]
\in \mathbb{R}^{2m}, 
\label{eq:rfp_map}  
\end{equation}
where $2m=D$ by construction. No learnable parameters are involved in this mapping, and the Fourier projection is applied directly to the raw patch vector $\mathbf{z}_i$, not to the output of any learnable transformation.  
In the expectation over the random draw of $B$, inner products in the RFP space approximate a shift-invariant kernel on the original patch space. This interpretation is not used explicitly in training but provides intuition for why the representation preserves coarse similarity structure while discarding fine detail. For additional implementation details, including ablation studies and an analysis of reconstruction fidelity, please refer to Appendix~\ref{sec:rfp_results}.

The scale $\sigma$ controls the frequency bandwidth of this kernel:
$\langle \phi(z_i), \phi(z_j) \rangle \approx \exp\!\left(-2\pi^{2}\sigma^{2}\,\|z_i - z_j\|^{2}\right)$.
Larger $\sigma$ places more spectral mass at high frequencies and makes the map
harder to invert. We fix $\sigma = 10$, placing the projection in the maximally
non-invertible regime where per-token spatial information cannot be recovered
token-by-token.  As shown in Appendix Figure~\ref{fig:rfp_new}, the log-spectral distance between the original and RFP radial power spectra increases monotonically with $\sigma$ from $\approx 0.79$ at $\sigma=0.005$ to $\approx 2.42$ at $\sigma=5$ and saturates beyond $\sigma \approx 0.5$ across all $13$ SDO channels; crucially, the RFP retains learnable structure even in this saturated regime, since spectral mass is redistributed from low to high radial frequency rather than collapsed to noise.

During training, exactly one of the two representations is selected for each patch:
\begin{equation}\label{eq:themaineq}      
\mathbf{e}_i =
\begin{cases}  
\mathbf{e}_i^{\text{vis}}, & \text{with probability } \rho, \\
\mathbf{e}_i^{\text{rfp}}, & \text{with probability } 1-\rho,
\end{cases}
\qquad \rho = 0.25.
\end{equation}
This stochastic view selection is performed independently across patches and training iterations. As a result, the encoder observes a mixture of high-fidelity tokens and frequency-compressed tokens, both anchored to the same underlying image but differing in their information content.

The Fourier-based representation is inherently lossy for three reasons: (1) it reduces dimensionality from $P_d$ to $D$, (2) relies on a fixed random projection, and (3) uses periodic sinusoidal mappings that introduce global non-injectivity.
    
Thus, individual RFP-transformed tokens cannot be inverted to recover the patch 
exactly, while still retaining sufficient structure to guide representation learning when combined with the visible tokens and spatial context.

Both representations are augmented with a shared 2D Fourier positional encoding. 
Let $c_f^x = \cos(2\pi f x_i)$ and $s_f^x = \sin(2\pi f x_i)$, and similarly for $y_i$. The positional embedding is:
\begin{equation} 
\mathbf{p}_i = \bigoplus_{f \in \mathcal{F}} 
\left[c_f^x,\; s_f^x,\; c_f^y,\; s_f^y \right]
\in \mathbb{R}^D,  
\end{equation}
where we use the direct sum operator, and $\mathcal{F} = \{1, \ldots, G/2\}$ contains $D/4$ linearly spaced frequencies.   

$G = H/P$ is the number of patches per spatial dimension. This deterministic  
encoding is added to both $\mathbf{e}_i^{\text{vis}}$ and $\mathbf{e}_i^{\text{rfp}}$,  
ensuring that the spatial location information is preserved.
The encoder is trained jointly with a decoder to reconstruct the original image from the mixed-view token sequence, minimizing the Mean Squared Error (MSE) loss.    
Reconstruction      
depends on integrating information across heterogeneous representations and across space, rather than on per-token inversion.  
This training regime can be interpreted as a multi-view self-supervised objective, where different representations provide complementary, but individually insufficient, information about the same signal. 

\subsection{Scaling-Up Pretraining: Model Parallelism} \label{sec:parallelism}  

The sequences processed by our model are long, leading to large memory requirements. This limits the size of the model which can be hosted on a single GPU. Both memory and computational complexity scale inverse-quadratically with patch size, e.g. leading to four times longer sequences when scaling from patch size $16 \times 16$ to patch size $8 \times 8$. 
 
To mitigate both issues, we employ two-way model parallelism: feature parallelism and sequence parallelism, both of which are standard in contemporary LLM implementations (e.g., Megatron-LM~\cite{Shoeybi2019,Korthikanti2022}). We discuss each in turn.

\emph{Feature parallelism}:
We split the embedding dimension across the attention and MLP layers in all Transformer blocks.
Feature parallelism follows a fork-join pattern, enabled by the fact that both attention and MLP layers begin and end with a linear projection. In attention layers, these correspond to the QKV and output projections. The input and output of each layer remain serial in the feature dimension, while intermediate representations are projected into a feature-split space via column-wise parallel matrix multiplication. The final projection recombines the shards using row-wise parallel matrix multiplication. Importantly, gradients leaving the column-wise multiplication must be reduced across the feature-split communication group.

\begin{figure*}[t]        
    \centering 
    \includegraphics[width=0.96\textwidth, keepaspectratio]{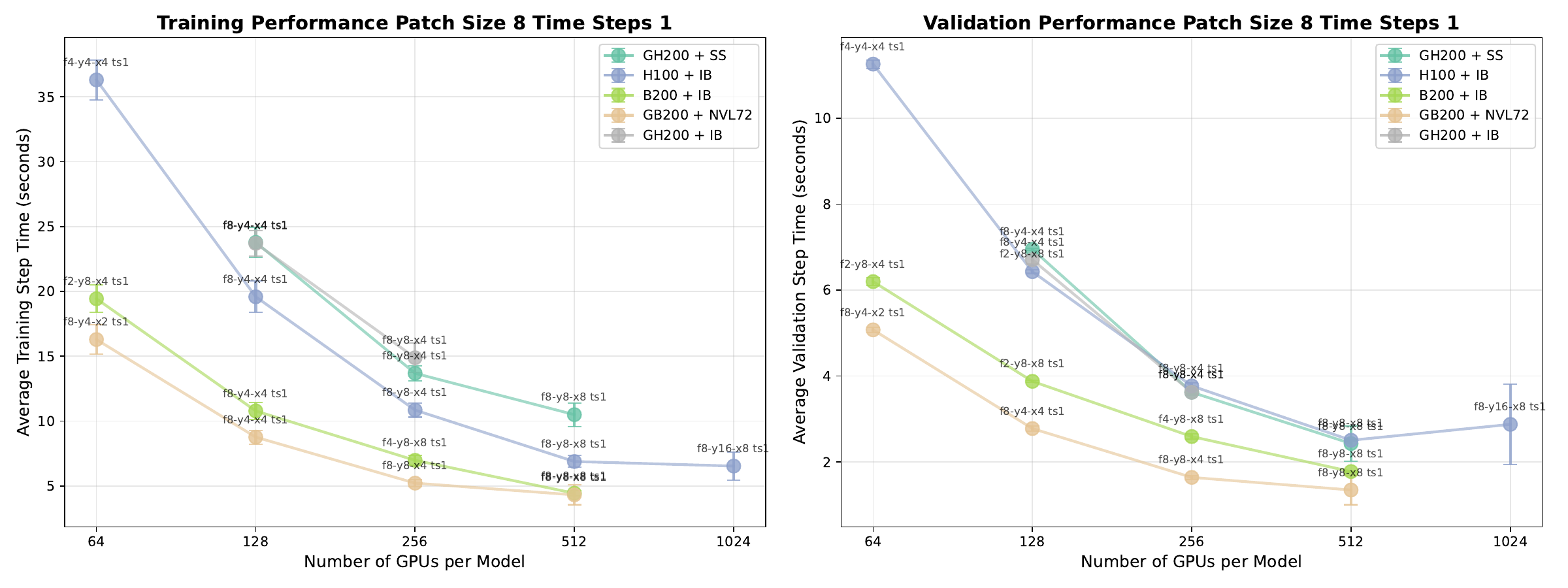}  
    \caption{Single batch step time for training (left) and validation (right) vs number of GPUs for different GPU and network interconnect architectures with context tokens $>$ 3M and patch size $8 \times 8$.}         
    \label{fig:scaling}         
\end{figure*}

Feature parallelism is most beneficial if embedding dimensions are large. In our setting, the embedding dimension size is moderate, which limits the benefits of feature parallelism since smaller local matrix sizes underutilize the GPU. Nevertheless, we observe near-linear speedups with a feature-parallelization degree of 2 or 4 for patch sizes of 16×16. For smaller 8×8 patches, 8-way feature parallelism is more effective as shown in Figure~\ref{fig:scaling}. This is largely because attention layers are embarrassingly parallel in the feature dimension, as parallelism is performed across heads. Therefore, no communication in feature direction is performed in the attention step. For models with long sequences, where the attention layer dominates, the speedup is almost linear. 

\emph{Sequence parallelism}: This mode resembles classical domain decomposition used in HPC applications. We partition the spatial domain along $x$ and $y$ into equally sized chunks ($N_x$ and $N_y$), which implicitly splits the Transformer sequence into $N_x \times N_y$ segments. Operations such as MLP layers act on a per-token basis and are thus trivially parallel in the sequence dimension. However, attention layers couple every token to every other token in the global sequence, requiring a sequence-parallel attention formulation.\footnote{Note that in LLM jargon, sequence parallelism is commonly referred to as context parallelism.} 

To facilitate the aforementioned model parallelism efficiently, we use the distributed layers from the   
NVIDIA Transformer Engine (TE) library~\cite{nvidia_transformer_engine}. While TE supports the most performance critical layers of our model, such as attention, some of our layers still need custom parallelism implementations. Notably, those are the input and output adapters which employ masking. To optimize performance, we implement rank-local masking by processing tokens on a per-shard basis rather than performing global masking and reshuffling. While rank-local masking enforces a more uniform distribution of masked regions across shards compared to global masking, we observed no degradation in performance.

\begin{figure}[tb!]          
    \centering  
    \includegraphics[width=0.735\linewidth]{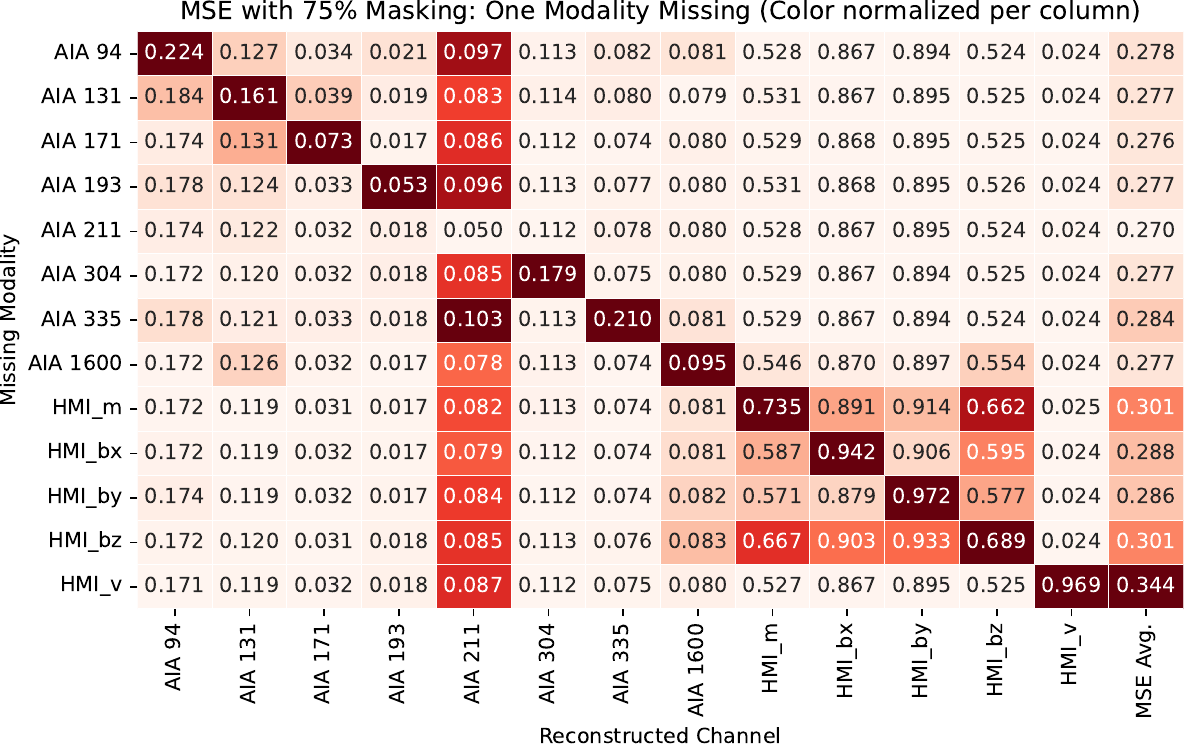}  
    \caption{Reconstruction performance (MSE) with $75\%$ masking when a modality is missing. Color normalized per column, per reconstruction modality. Rightmost column is mean reconstruction error.} 
    \label{fig:missingmod}       
\end{figure}

For MLP and Attention, feature parallelism is facilitated by the \texttt{tp\_group} argument and related parameters. TE takes care of all relevant gradient reductions related to data gradients using all-reduce communication patterns.  
To facilitate context parallelism, we use the TE's \texttt{cp\_group} attribute within attention layers, effectively implementing our sequence parallelism strategy. This is implemented by a distributed version of FlashAttention~\cite{Dao2022}\footnote{We effectively use a fused kernel variant which is offered by TE; the general principle is the same as that of FlashAttention.}, using a round-robin subsequence exchange based on NCCL point-to-point (p2p) communication (sometimes referred to as send-receive communication pattern). For each round-robin step, all individual p2p communications are bundled into a single big batch to mitigate NCCL overhead and enforce lightweight synchronization between each exchange step. This significantly reduces performance variability at larger scales.  
Another benefit from using TE for our performance critical layers is that it supports FP8 (as well as FP4), precision arithmetic. This is enabled via autocasting and only eligible layers are converted. 
Most of our layers operate in BFLoat16 with the exception of MLP and Attention and some other linear layers, which can operate in FP8.   
We also experimented with FP4 precision arithmetic on NVIDIA Blackwell architectures, but those is currently limited to MLPs. Since our MLPs are not performance critical, we do not observe significant speedup from FP4 precision, and we thus employ BF16+FP8 mixed precision.

Figure \ref{fig:scaling} displays strong scaling performance of our model for patch size $8 \times 8$ with FP8 attention and MLP precision for a single global sample and varying GPU counts. We also tested different GPU architecture generations and network interconnects.
We observe that the model heavily benefits from NVLink 72 (NVL72) system architectures, because p2p communication time is significantly reduced (attributed to improved all-to-all/p2p bandwidth and lower latency). This effect becomes more subtle when running the model across more NVLink islands, because in this case the IB connection between the islands becomes the bottleneck. Therefore, at around 512 GPUs the performance on the GB200 + NVL72 and B200 + IB system is comparable. In general, our code performs better for larger NVLink islands, as shown by the improved performance of H100 + Infiniband (IB) compared to GH200 + IB and GH200 + Slingshot (SS).  
The attention kernel of transformer engine is highly optimized, so the ring exchange step becomes more expensive than the local attention step around local sequence lengths of around 10K tokens. This limits the strong scalability in sequence dimension. However, scalability can be improved by increasing the number heads and thus employing a higher degree of feature parallelism as well as data parallelism.  

Leveraging these architectural optimizations, we pretrain our multi-modal foundation model on $128$ NVIDIA GH200 GPUs. Pretraining took 260 wall-clock hours on 128 GH200 GPUs (33{,}280 GPU-hours). The 1024-GPU runs in Figure~\ref{fig:scaling} show how far the recipe scales; they are not required to train or use the model, and all downstream experiments run on a single GPU.
  
To accommodate the massive memory requirements, where even a coarser $16 \times 16$ patch size generates $851,968$ tokens ($65,536$ tokens for each of the $13$ modalities), we actively employ the aforementioned feature and sequence parallelism (tensor parallelism) alongside mixed precision. The model is trained with a micro-batch size of $1$ per GPU, achieving an effective global batch size of $128$. Throughout pretraining, we optimize the network using AdamW paired with a cosine annealing learning rate schedule. For additional implementation details about model parallelism, please refer to Appendix~\ref{sec:appendix_parallelism}.

\section{Evaluation and Results}
\label{sec:results}
In this section, we evaluate our foundation model capabilities and explore its learned representations. First, we analyze the effect of patch size scaling and compare our reconstruction results with existing methods. Second, we assess the model's ability to use a few modalities to infill entirely missing modalities. Third, we evaluate the transferability of the frozen latent space to four downstream tasks: Active Region (AR) segmentation, solar flare forecasting, solar wind speed prediction and Extreme Ultraviolet Variability Experiment (EVE) spectra prediction. Finally, we probe the latent space using multiple decoders to understand the optimization dynamics of large-scale multi-modal pretraining.

\begin{figure*}[t]            
    \centering 
    \includegraphics[trim={0cm 0 0 2.9cm}, clip,width=0.92\textwidth, keepaspectratio]{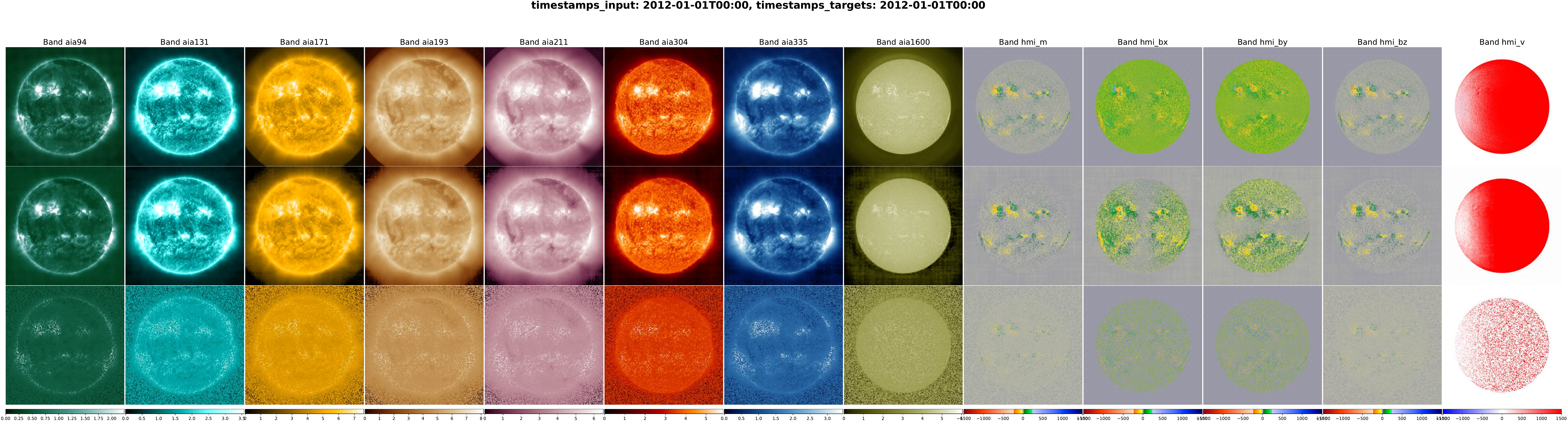}   
    \caption{Zero-shot reconstruction of all modalities including AIA and HMI with $75\%$ masking. Top row: Target prediction; Middle row: Generated reconstruction; Bottom row: Input to the model.}      
    \label{fig:zer_shot_recon}          
\end{figure*}

\textbf{Patch-Size Scaling}. To establish the usefulness of scaling the context window to 3 million tokens, we first evaluate the impact of patch size on model performance. Under identical training conditions, shifting the architecture from a $32 \times 32$ to a $16 \times 16$ patch size yields a 14.3\% reduction in validation loss within 5 epochs (Appendix \ref{sec:appendixpatchscaling}). This improvement confirms that our architecture follows the vision patchification scaling law $\mathcal{L} \propto N_{\text{tok}}^{-\alpha}$ characterized by \cite{Wang2025}. Moving to our final full-scale $8 \times 8$ model yields proportionally better loss. 

\textbf{Reconstruction Performance}. We evaluate zero-shot reconstruction of high-resolution solar representations under a 75\% masking rate. Direct comparisons with prior models are difficult due to differences in architectures, resolutions,  pre-training objectives, alongside the lack of a public model weights 
release (e.g., Solaris \cite{Majid2025}). To enable a head-to-head comparison with available open-source models, (1) we adapt the native-resolution Surya model \cite{Roy2025, Roy2025b} for current-timestep prediction (rather than its default autoregressive forecasting) and (2) downsample our outputs to match the $512 \times 512$ resolution constraints of SDO-FM. As detailed in Table \ref{tab:aiacomparison}, our Random Fourier Projection (RFP) pretrained model significantly outperforms these baselines. It reduces the mean AIA reconstruction error by an order of magnitude compared to Surya (339.9 versus 11,537.5) and substantially improves upon SDO-FM (23,200.3). Ultimately, our method establishes a new reconstruction benchmark while effectively scaling to $4096 \times 4096$ resolution with joint AIA and HMI support.  

\textbf{Effect of Missing Modalities.}  
In operational space weather forecasting, sensor dropouts and instrument calibrations frequently result in missing data. To emulate this, we performed an experiment with complete masking of few channels while maintaining the 75\% spatial masking rate. The omission of individual AIA channels (e.g., 94, 131, or 171 \AA) results in only marginal increases in the average MSE, indicating that the model successfully exploits the abundant cross-modal relationship. As seen in Figure \ref{fig:missingmod}, the architecture is highly sensitive to the loss of specific HMI components, particularly the line-of-sight velocity field (\texttt{hmi\_v}). The removal of \texttt{hmi\_v} pushes the average MSE to 0.344. This discrepancy aligns with the underlying solar physics: the velocity field represents a distinct kinematic modality with almost no direct visual proxies in the AIA thermal passbands. Complete degradation matrices are provided in Appendix \ref{sec:missingmodality}.

To test the practical utility of these representations, we evaluate the frozen encoder on four downstream tasks from SuryaBench \cite{Roy2026SuryaBench} (Tables~\ref{tab:AR_segmentation}--\ref{tab:eve_results})

\textbf{Downstream protocol.} We re-ran every baseline ourselves under a shared protocol. All models use the published task-specific SuryaBench train/validation/test splits, which are temporally separated with leakage buffers, and the same fixed $10\%$ subset of the training labels per task, probing the practically relevant low-label regime. Every model receives the same single AIA 94\,\AA{} channel and is trained for the same number of epochs. Our encoder is frozen and only a lightweight task head is trained; Surya \cite{Roy2025} is adapted with LoRA \cite{hu2022lora}, as in its original paper; SegFormer \cite{xie2021segformer}, U-Net \cite{ronneberger2015u}, ResNet \cite{he2016deep} and AlexNet \cite{krizhevsky2012imagenet} are trained end-to-end. We report mean $\pm$ standard deviation over 3 seeds, which vary initialization and data order.

\textbf{Active Region Segmentation.} With a two-layer convolutional head, our model reaches $61.12$ Dice and $44.01$ IoU (Table~\ref{tab:AR_segmentation}). Both transformers outperform the CNN by a wide margin (Surya and SegFormer each gain about $18$ Dice points over U-Net), and our frozen encoder improves on the LoRA-adapted Surya by a further $1.3$ Dice and $1.4$ IoU points, a gap larger than the seed-to-seed spread of either model.

\textbf{Solar Flare Forecasting.} The task is binary: predict whether an M1.0-class or stronger flare occurs within the $24$\,h following the observation. Our model raises TSS from $0.397$ (Surya) to $0.557$ and recall from $0.424$ to $0.644$ (Table~\ref{tab:flare_results}). It is also the most stable across seeds (TSS std $0.056$ vs.\ $0.098$--$0.164$ for the baselines), which matters for a rare-event task where only a fraction of the labelled examples are positive.

\textbf{Solar Wind Speed Prediction.} The model regresses the solar wind speed measured at L1 (OMNI) four days after the observation. Both foundation models are far ahead of the CNNs (over $40\%$ lower MAE than the best CNN, ResNet-18), while our model and Surya are within one standard deviation of each other (MAE $0.125$ vs.\ $0.127$; Table~\ref{tab:wind_results}). We therefore read this task as parity with Surya rather than an improvement.

\textbf{EVE Spectra Prediction.} We predict the full $1343$-channel EVE irradiance spectrum \cite{Woods2012} one hour ahead, using a Perceiver-style attention head \cite{jaegle2021perceiver}. Against Surya, our model reduces mean MAE by $19.9\%$, MAPE by $12.9\%$ and RMSE by $10.3\%$ (Table~\ref{tab:eve_results}), with the tightest spread on RMSE and MAPE; Surya's spread is tighter on MAE. With three seeds we emphasise effect sizes and run-to-run variation rather than definitive significance claims.

Across all four tasks the frozen encoder, given a single channel and $10\%$ of the labels, attains the best mean on every metric, indicating that native-resolution pretraining yields a feature space that transfers to dense prediction, rare-event classification and scalar and spectral regression even when downstream input modalities are severely restricted.

\begin{table*}[t]
\centering

\caption{Per-channel and mean reconstruction error across AIA wavelengths (lower is better).}
\label{tab:aiacomparison}
\resizebox{\textwidth}{!}{
\begin{tabular}{lccccccccc}
\toprule
\textbf{Experiment} & \textbf{aia131} & \textbf{aia1600} & \textbf{aia171} & \textbf{aia193} & \textbf{aia211} & \textbf{aia304} & \textbf{aia335} & \textbf{aia94} & \textbf{mean\_aia} \\
\midrule
\textbf{SDO-FM}         & 62.071 & 312.539 & 31206.247 & 141385.411 & 11499.586 & 1088.171 & 44.245 & 4.499 & 23200.346 \\
\textbf{Surya}          & 70.843 & 997.662 & 25111.951 & 53256.142  & 11014.614 & 1779.434 & 64.925 & 4.668 & 11537.530 \\
\textbf{Ours}           & \textbf{12.677} & \textbf{10.985} & \textbf{1119.857} & \textbf{1019.123} & \textbf{518.076} & \textbf{37.397} & \textbf{1.157} & \textbf{0.444} & \textbf{339.964} \\
\bottomrule
\end{tabular}
}

\vspace{1em}

\footnotesize
\begin{minipage}[t]{0.36\textwidth}
\centering
\caption{AR segmentation.}
\label{tab:AR_segmentation}
\setlength{\tabcolsep}{2pt}
\begin{tabular}{lcc}
\toprule
\textbf{Model} & \textbf{IoU\,(\%)}\,$\uparrow$ & \textbf{Dice\,(\%)}\,$\uparrow$ \\
\midrule
U-Net           & \meanstd{26.10}{0.43} & \meanstd{41.40}{0.54} \\
SegFormer       & \meanstd{41.98}{0.68} & \meanstd{59.13}{0.67} \\
Surya (LoRA)    & \meanstd{42.65}{0.85} & \meanstd{59.79}{0.83} \\
\textbf{Ours (frozen)} & \meanstdbest{44.01}{0.73} & \meanstdbest{61.12}{0.70} \\
\bottomrule
\end{tabular}
\end{minipage}
\hfill
\begin{minipage}[t]{0.635\textwidth}
\centering
\caption{Solar flare forecasting ($\geq$M1.0 within 24\,h).}
\label{tab:flare_results}
\setlength{\tabcolsep}{2pt}
\begin{tabular}{lcccc}
\toprule
\textbf{Model} & \textbf{TSS}\,$\uparrow$ & \textbf{HSS}\,$\uparrow$ & \textbf{F1}\,$\uparrow$ & \textbf{Recall}\,$\uparrow$ \\
\midrule
AlexNet         & \meanstd{0.258}{0.155} & \meanstd{0.342}{0.170} & \meanstd{0.381}{0.172} & \meanstd{0.270}{0.159} \\
ResNet-50       & \meanstd{0.267}{0.098} & \meanstd{0.335}{0.094} & \meanstd{0.389}{0.089} & \meanstd{0.294}{0.102} \\
Surya (LoRA)    & \meanstd{0.397}{0.164} & \meanstd{0.466}{0.161} & \meanstd{0.514}{0.161} & \meanstd{0.424}{0.168} \\
\textbf{Ours (frozen)} & \meanstdbest{0.557}{0.056} & \meanstdbest{0.511}{0.038} & \meanstdbest{0.580}{0.032} & \meanstdbest{0.644}{0.078} \\
\bottomrule
\end{tabular}
\end{minipage}

\vspace{0.8em}

\begin{minipage}[t]{0.38\textwidth}
\centering
\caption{Solar wind speed.}
\label{tab:wind_results}
\setlength{\tabcolsep}{2pt}
\begin{tabular}{lcc}
\toprule
\textbf{Model} & \textbf{MAE}\,$\downarrow$ & \textbf{RMSE}\,$\downarrow$ \\
\midrule
ResNet-18       & \meanstd{0.220}{0.108} & \meanstd{0.253}{0.112} \\
ResNet-50       & \meanstd{0.368}{0.019} & \meanstd{0.431}{0.058} \\
Surya (LoRA)    & \meanstd{0.127}{0.007} & \meanstd{0.161}{0.008} \\
\textbf{Ours (frozen)} & \meanstdbest{0.125}{0.011} & \meanstdbest{0.154}{0.018} \\
\bottomrule
\end{tabular}

\end{minipage}
\hfill
\begin{minipage}[t]{0.61\textwidth}
\centering
\caption{EVE spectra prediction, one hour ahead.}
\label{tab:eve_results}
\setlength{\tabcolsep}{2pt}

\begin{tabular}{lccc}
\toprule
\textbf{Model} & \textbf{RMSE\,($10^{-2}$)}\,$\downarrow$ & \textbf{MAPE\,(\%)}\,$\downarrow$ & \textbf{MAE\,($10^{-2}$)}\,$\downarrow$ \\

\midrule
ResNet-50       & \meanstd{4.120}{2.820} & \meanstd{3.290}{1.460} & \meanstd{1.824}{0.923} \\
AlexNet         & \meanstd{1.340}{0.176} & \meanstd{1.727}{0.250} & \meanstd{0.764}{0.180} \\
Surya (LoRA)    & \meanstd{1.333}{0.140} & \meanstd{1.640}{0.130} & \meanstd{0.722}{0.044} \\
\textbf{Ours (frozen)} & \meanstdbest{1.196}{0.061} & \meanstdbest{1.429}{0.127} & \meanstdbest{0.578}{0.064} \\
\bottomrule
\end{tabular}
\end{minipage}

\vspace{0.5em} 
\raggedright
Tables~\ref{tab:AR_segmentation}--\ref{tab:eve_results}: single AIA 94\,\AA{} input, $10\%$ of the SuryaBench training labels, mean $\pm$ std over 3 seeds. Ours: frozen encoder; Surya: LoRA; all other baselines trained end-to-end. Solar wind errors are on normalized speed.
\end{table*}

\textbf{Latent Modality Entanglement.}                        
To probe the internal structure of our shared latent space, we designed a controlled decoder-specialization experiment (Appendix \ref{sec:appendixdecoderspeci}). We froze the multi-modal encoder and trained two independent decoders from scratch, one for AIA and one for HMI. The two decoders behaved very differently. The AIA decoder converged smoothly, while the HMI decoder showed a sharp phase transition: as shown in Appendix Figure \ref{fig:dual_decoder}, its reconstruction loss stayed nearly flat for thousands of steps and then dropped abruptly. We interpret this asymmetry as evidence that the shared latent space is dominated by AIA-aligned directions, with HMI information concentrated in a smaller, nearly orthogonal subspace. The random HMI decoder is initially misaligned with this subspace and produces almost no useful gradient signal; training slowly rotates it into alignment, at which point reconstruction succeeds rapidly. This staged alignment-driven dynamic, where weaker directions in a structured representation are learned only after a long plateau, matches the analytical picture of learning in deep linear networks given, for example, by \cite{saxe2013exact}.    
Crucially, the fact that HMI is recovered \emph{at all} shows that the encoder retains HMI information in the latent space rather than discarding it; the prolonged plateau shows that this information is stored in directions distinct from those carrying AIA information.    
Together, these observations indicate that the encoder organizes modality-specific physics into approximately orthogonal subspaces within the shared latent space.

\section{Conclusion} \label{sec:conclusion}     

We introduced the first native-resolution vision foundation model for heliophysics, scaling the context window beyond 3 million tokens to process 13 independent observations without spatial downsampling. By combining two-way model parallelism with a Random Fourier Projection (RFP) method, we enable the model to \emph{efficiently} learn physically grounded cross-modal representations, and we validate this claim through reconstruction and downstream application experiments. Our frozen encoder extracts highly transferable features, achieving state-of-the-art results on all the four downstream task: dense prediction (AR segmentation downstream task), classification (Solar flare prediction, task), regression (solar wind prediction), and stringent spectral regression (EVE irradiance prediction downstream task).

\textbf{Limitations and Future Works.}          
While our RFP pretraining objective successfully captures complex multiscale spatial topologies, it focuses exclusively on instantaneous spatial representations and does not explicitly model temporal dynamics. Consequently, the current architecture cannot natively extrapolate solar evolution over time. Building upon the robust representations established here, future work will leverage this well-structured frozen spatial latent space as a foundation for temporal modeling.   
We aim to utilize advanced generative frameworks, such as continuous-time flow matching or autoregressive Transformers, operating directly within this latent space to accurately forecast the dynamic evolution of solar phenomena.   

\textbf{Acknowledgments} This work is supported by NASA Grant 80MSFC25M0084. The Authors acknowledge the NSF NAIRR Pilot and NVIDIA for providing support under grant no. NAIRR240178. The authors would also like to thank NASA Advanced Supercomputing (NAS) Division for their compute support. We also acknowledge computational support from the NAIRR Deep Partnership with NVIDIA, and the Swiss National Supercomputing Centre (CSCS). The authors are grateful to the scientific and engineering team that developed Surya 1.0 for valuable insight and discussions.
\newpage

\bibliographystyle{unsrtnat} 
\bibliography{references}  

\newpage 

\appendix

\section*{Appendix: Supplementary Material for `Beyond 3 Million Tokens: A Multi-Modal Foundation Model for Full-Resolution Heliophysics'}       

The Appendix of this paper is organized as follows. First, in Appendix~\ref{sec:dataset}, we describe the SDO data we use. This is in continuation of the description of the data in Section \ref{sec:maintextsdodata} in the main paper. Next, in Appendix~\ref{sec:appendixmethod}, we provide further information about the proposed method (i.e. following-up the analysis and presentation of our method in Section \ref{sec:stage1}). In Appendix~\ref{sec:appendix_parallelism}, more information about the model parallelism, i.e. both feature parallelism and sequence parallelism, is provided (i.e. in continuation of the analysis and discussion in Section \ref{sec:parallelism} in the main paper).

Furthermore, the impact of masking rate and the effect of missing modalities is examined in Appendix \ref{sec:appendixmaskrate} and Appendix \ref{sec:appendimissmod}, respectively. This is in continuation of the evaluation and results presented in Section \ref{sec:results} in the main paper.  
Moreover, in Appendix \ref{sec:appendixpatchscaling}, we examine and discuss the patch scaling ablation results for our model. 

\textbf{Downstream task of Active Region (AR) segmentation.} 
The further evaluation results and analysis for our multi-modal heliophysics foundation model on the downstream task of Active Region (AR) segmentation is presented in Appendix \ref{sec:appendix_arsegmentation}. This is following-up the evaluation and analysis of our main results in Section \ref{sec:results} in the main paper.

\textbf{Downstream task of EVE prediction.}  
In addition, the further results for the downstream task of EVE prediction are presented and examined in Appendix \ref{app:eve_curves}.

Furthermore, the further results for the comparison of MAE versus Fourier-MAE on SDO AIA and HMI data are presented and discussed in Appendix \ref{sec:appendixmae}. Next, Appendix \ref{sec:appevisitoken} examines the results for the visible token ratio $\rho$ sensitivity analysis.  
In Appendix \ref{sec:missingmodality}, we present the detailed results for the masking rates and channel masking. This is in continuation of Appendix \ref{sec:appendixmaskrate} (and \ref{sec:appendimissmod}), as well as of the main results presented in Section \ref{sec:results} in the main paper.
Finally, Appendix \ref{sec:appendixdecoderspeci} presents and discusses the results of the experiment when the decoder is trained and the multi-modal encoders are frozen. Importantly, in this part of the Appendix, we also examine and analyze the phase-transition-like HMI loss drop during decoder-only finetuning in Figure \ref{fig:dual_decoder}.

\section{Preparation of SDO data}\label{sec:dataset} 
We follow the SDO preprocessing and normalization protocol used in Surya \cite{Roy2025,Roy2025b}, using eight AIA and five HMI channels at $4096\times4096$ resolution and a 12-minute cadence. We modify the temporal coverage and partitioning to include observations from 2010--2011, 2013--2021, and 2023--2024, including Solar Cycle 25. For each included year from 2011 onward, days 16--31 are assigned to validation and days 61 onward to training, leaving days 1--15 and 32--60 as temporal buffers. The 2010 training data begin on June 1, with no validation observations from that year. Neither partition includes 2012 or 2022. 

\section{Further information about the proposed method}\label{sec:appendixmethod}        

\begin{table}[t]  
\centering
\footnotesize
\caption{Comparison of heliophysics foundation models. $^\dagger$Surya treats all 13 channels as a single combined input tensor, not as independent modalities with per-channel adapters. $^\ddagger$SDO-FM uses the SDOML dataset downsampled to $512\times512$. $^\star$Solaris uses only AIA channels at downsampled resolution. Context tokens are computed as $(\text{channels}) \times (H/P)^2$.}
\label{tab:modelcomparison}\label{tab:model_comparison}    
\renewcommand{\arraystretch}{1.1} 
\setlength{\tabcolsep}{2.9pt} 
\begin{tabular}{lcccc}
\toprule
\textbf{Property} & \textbf{SDO-FM} & \textbf{Solaris} & \textbf{Surya} & \textbf{Ours} \\
\midrule
\textbf{Architecture} & NVAE / MAE & 3D Swin Transf. & Spectral + LS Attn. & ViT + RFP \\
\textbf{Parameters} & --- & 109M & 366M & 193M \\
\textbf{Resolution} & 512$\times$512$^\ddagger$ & 512$\times$512$^\star$ & 4096$\times$4096 & 4096$\times$4096 \\
\textbf{Instruments} & AIA (+ EVE) & AIA only$^\star$ & AIA + HMI$^\dagger$ & AIA + HMI \\
\textbf{Channels used} & 9 AIA & 7 AIA & 13 (combined)$^\dagger$ & 13 (independent) \\
\textbf{Modality treatment} & Combined & Combined & Combined$^\dagger$ & Per-modality adapters \\
\textbf{Context tokens} & $\sim$9k & $\sim$7k & $\sim$65k & $\sim$852k scaled to $\sim$3.4M \\
\textbf{Pretraining task} & MAE reconstruction & 12h forecasting & 1h forecasting + rollout & RFP reconstruction \\
\textbf{Temporal modeling} & Single-frame & Temporal (12h) & Temporal (AR rollout) & Single-frame \\ 
\textbf{Training data span} & 2010--2023 & 13 years & 9 years & $\sim$15 years \\
\textbf{HMI vector fields} & \ding{55} & \ding{55} & \ding{51} & \ding{51} \\
\textbf{Missing modality robustness} & Not evaluated & Not evaluated & Not evaluated & \ding{51} (Figure \ref{fig:missingmod})\\ %
\midrule 

\end{tabular}
\end{table}

The main method of our proposed model is presented in Section \ref{sec:method}. In addition, in Table \ref{tab:modelcomparison}, we compare our multi-modal heliophysics foundation model to other existing heliophysics foundation models (SDO-FM, Solaris, Surya).  
Strong solar flares events       
(e.g., X-class)     
can disrupt avionics and satellite-based navigation, affecting commercial aircrafts (i.e. see also Section~\ref{sec:introduction}).
This motivates the need for accurate and early forecasting of solar activity \cite{Roy2025b,Roy2025,Pandey2024,Nishizuka2018,Shirke2026}.       
The importance of this paper's research was underscored also by the November 2025 Airbus A320 incident in which Airbus issued a global precautionary fleet action after an aircraft experienced uncommanded maneuvers due to intense solar radiation from an X-class solar flare. This event in 2025 demonstrated that current space weather warning systems lack the precision to protect modern fly-by-wire avionics.  
In addition, as we also discussed in Sections~\ref{sec:introduction} and \ref{sec:dataset}, solar flares, CMEs, and geomagnetic storms can damage power grids on Earth \cite{Roy2025b,JingjingWang2025,Goodwin2025,McGregor2017,ChetrajPandey2022, butka2026, tirona2026}, causing several-hour power outages and blackouts (for example, the Hydro-Québec event in 1989).  

Furthermore, different from methods that use masking (e.g., \cite{Szwarcman2025}, \cite{Mizrahi2023}, and \cite{Li2024}, as well as \cite{RomanBachmann2024}, \cite{Cong2022}, \cite{Jakubik2025}, and \cite{Chang2022}), we utilize RFP in our  model to improve performance.
In addition, our multi-modal heliophysics foundation model learns generalizable representations and subsequent stages can focus exclusively on learning dynamical evolution in an already structured latent space using our model's encoder frozen \cite{Zheng2025,Guo2025,Ruhe2024,Cachay2023}. This separation ensures that spatial representation learning is decoupled from the temporal modeling to produce latent token sequences for accurate forecasting.

\section{Further information about model parallelism}\label{sec:appendix_parallelism}

We set up the feature and sequence parallel dimensions (labeled \texttt{f}, \texttt{y}, and \texttt{x}) using orthogonal NCCL communicators from the PyTorch \texttt{DeviceMesh} constructor. We create a common communicator for the joined \texttt{y}-\texttt{x} direction because it simplifies and speeds up communications related to sequence parallelism (the sequence is flattened into a 1D string of tokens). Since regular attention is permutation invariant, the strides of the splitting do not matter; thus,   
different model parallel grid decompositions are equivalent.  
Additionally, our code also supports traditional widely-used data-level parallelism.

TE does not reduce weight gradients across the respective dimensions. For example, all gradients for all MLP weights and biases have to be reduced across the sequence parallel dimension since all these weights are shared across this dimension. Those reductions are enabled using the post accumulation gradient hook logic in PyTorch. As soon as a gradient is fully computed on a given tensor, a registered post accumulation gradient hook is fired to compute averages or sums over model parallel dimensions.  
This setup enables modularity on layer level because each module is aware of which reductions need to happen in order to compute a full forward and backward pass. Furthermore, those hooks are completely overlapped with other computations in the backward pass. In fact, our profiles do not show exposed communications related to weight gradient reductions.

\section{Further discussion: The impact of masking rate}\label{sec:appendixmaskrate}        

\begin{figure}[!h]
    \centering
    \resizebox{\linewidth}{!}{\includegraphics{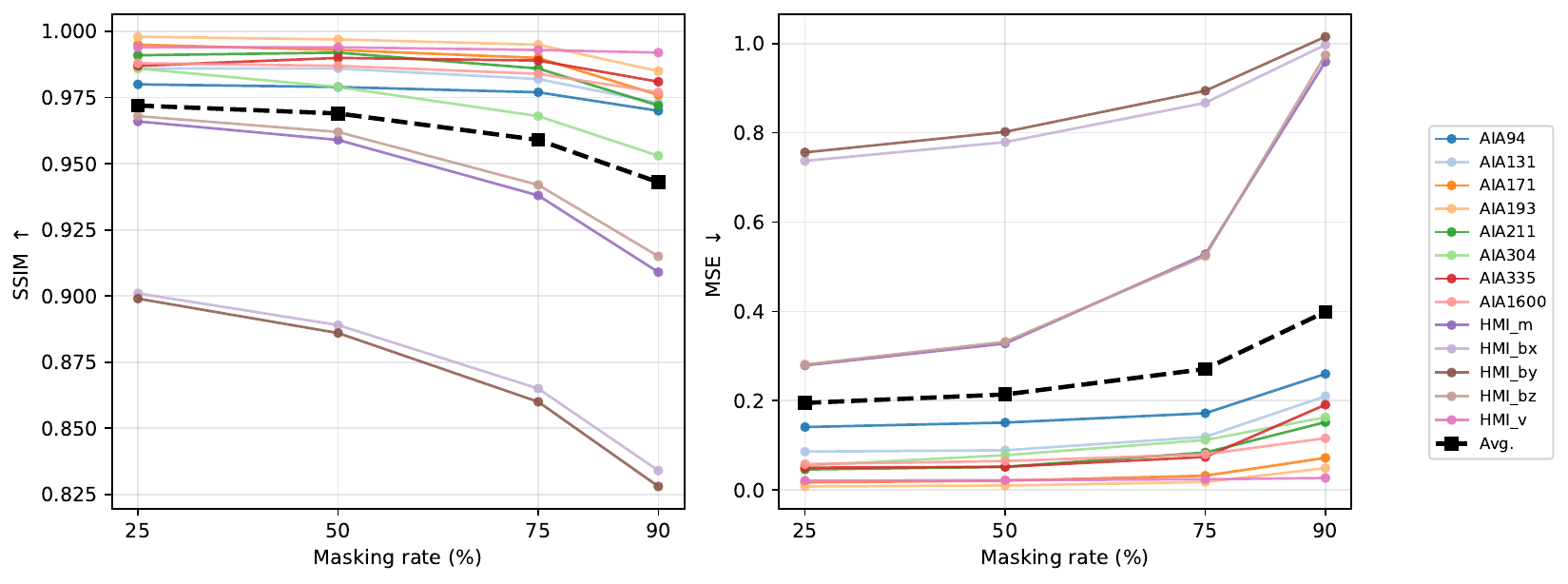}}
    \caption{Reconstruction evaluation (SSIM, MSE) of our model across various masking rates.}
    \label{fig:combined_results}    
\end{figure}

\textbf{Effect of Masking Rate.}                
To evaluate the model's generative capacity and structural accuracy, we present in Figure \ref{fig:combined_results} an analysis involving a spectrum of masking rates (from $25\%$ to $90\%$). 
We quantify reconstruction performance under varying levels of sparsity using  
MSE and SSIM. 
For each masking rate, we calculate  
a per-channel analysis covering AIA and HMI modalities, and a global average to demonstrate the model's consistency. 
The model exhibits stability at $25\%$ masking rate with average MSE $0.195$ and average SSIM $0.972$, which suggests that moderate masking is an effective regularizer.  
Even at the severe $90\%$,  
the model maintains high-fidelity reconstructions.

In continuation of the discussion above    
about Figure \ref{fig:combined_results}   
and the effect of the masking rate on the image reconstructions, AIA channels (and especially 171 and 193 \AA\ bands) exhibit low error rates, while HMI vector components ($B_x$, $B_y$, $B_z$) are difficult to reconstruct. This disparity is expected given the abundant cross-spectral correlations inherent in AIA's multi-thermal EUV channels. In contrast, the HMI transverse magnetic field components are orthogonal, and the velocity component (\texttt{hmi\_v}) is    
a distinct physical modality. This effect is further evidenced by the line-of-sight magnetic component (HMI\_m), which, despite being a magnetic modality, benefits from stronger structural correlations with its vector counterparts.

\section{Further discussion on the impact of missing modalities}\label{sec:appendimissmod}    

In continuation of the discussion in Section \ref{sec:results} about Figure \ref{fig:missingmod} and the effect of missing modalities on the task of reconstruction, the removal of AIA 211\AA\ results in the lowest mean MSE ($0.2696$), suggesting that its features are highly correlated with other EUV channels, that its absence does not hinder    
the global reconstruction task.

The difficulty in reconstructing HMI vector fields ($Bx$, $By$, and $Bz$), compared to AIA channels, stems from the fact that vector magnetic field components are largely orthogonal, and the velocity field represents a distinct physical modality with fewer spectral proxies. We also see a clear structural dependency between the line-of-sight and transverse magnetic field components (HMI\_m and HMI\_Bx). This relationship is physically expected, as these components are highly correlated, particularly in central disk locations where the geometry simplifies the relationship between the vector components.

\section{Further results: Patch scaling ablation}\label{sec:appendixpatchscaling} 
   
\textbf{Patch-size scaling ablation.}  
Under identical training conditions (same backbone, same RFP, same data), a $16\times16$ patch model achieves 14.3\% lower validation loss  
than a $32\times32$ model after 5 epochs. 
This is consistent with the patchification scaling law $\mathcal{L} \propto N_{\text{tok}}^{-\alpha}$ in 
\cite{Wang2025}, 
where $N_{\text{tok}} = (H/P)^2$ and $\alpha > 0$.  
Moving from $32\times32$ to $16\times16$, 
quadruples the token count; the observed improvement after only 5 epochs indicates the model is on the favorable side of this curve. Our full-scale $8\times8$ model quadruples the count again ($>$3M tokens across 13 modalities), and the downstream task superiority over Surya's $16\times16$ model provides   
evidence that the additional compute invested in finer patches yields significant measurable representational gains.

\begin{figure}[!h]
\centering 
\includegraphics[width=0.99\linewidth]{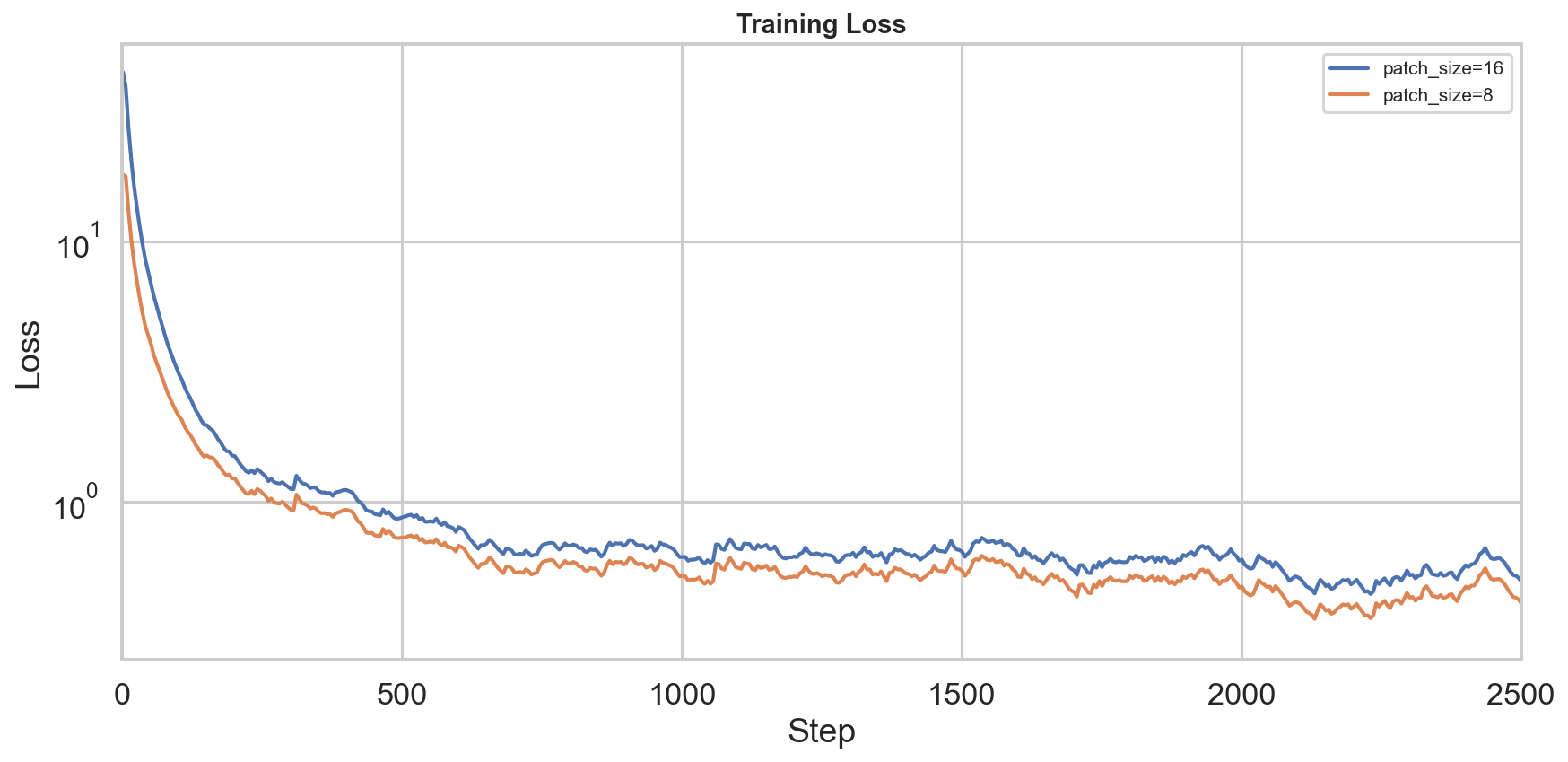}
\caption{Training reconstruction loss over epochs for patch sizes 8 and 16.}
\label{fig:train_recon_loss}
\end{figure}

In Figure \ref{fig:train_recon_loss}, we show patch scaling ablation results for patch sizes 8 and 16.

\section{Active Region (AR) segmentation downstream task and Comparison with Prior Heliophysics Models}\label{sec:appendix_arsegmentation}\label{sec:appendiComp}        

There are several 
differences in architecture, resolution, training data, and pretraining objective across the different heliophysics foundation models: SDO-FM operates at $512\times512$, Solaris uses only AIA channels, and Surya uses an autoregressive forecasting objective rather than masked reconstruction. 
On the downstream task of AR segmentation in Table \ref{tab:AR_segmentation} in the main text,
our frozen encoder outperforms thr LoRA-Surya by $+1.3$ Dice and $+1.4$ IoU points under the shared $10\%$-label, 3-seed exepriments.
Since Surya is the only prior model operating at native $4096\times4096$ with both AIA and HMI, it is the most fair comparison.   
In addition, in Table~\ref{tab:AR_segmentation} compares against a transfromer segmentation model (SegFormer) and a CNN (U-Net), both trained end-to-end. We retrain U-Net deliberately, since CNN segmentation is widely used in heliophysics, so it gives the researchers a familiar refrence point.

\begin{figure}[!h]       
    \centering 
    \includegraphics[width=0.99\linewidth]{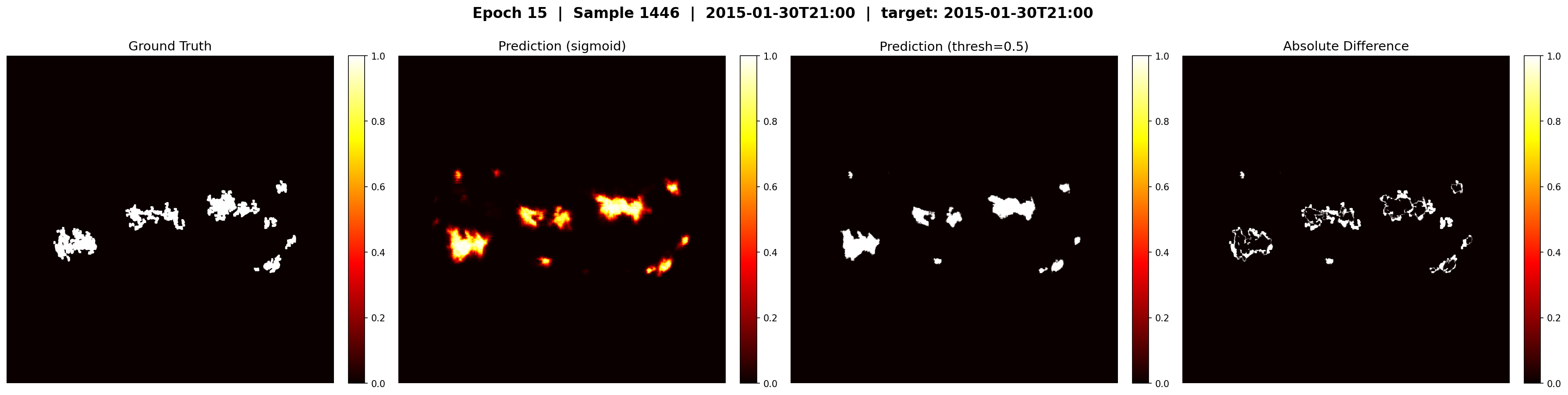}
    \caption{Reconstruction results by our heliophysics foundation model, at epoch 15.}  
    \label{fig:epoch15-sample1446}      
\end{figure}
In Figure \ref{fig:epoch15-sample1446}, we examine the results of our model on the downstream task of AR segmentation. 
The qualitative results show that the proposed multi-modal heliophysics foundation model is effective and can detect and segment active regions of the Sun.  
In fact, for this result, we see that the prediction is actually better than the ground truth as the ground truth is patchy and not continuous.

\textbf{Why RFP pretraining produces segmentation-ready features.} The connection is grounded in the information-theoretic structure of RFP. Given a patch $\mathbf{z}_i$ and its RFP embedding $\phi(\mathbf{z}_i)$ (Eq.~\eqref{eq:themaineq}), 
inner products in the projected space approximate a shift-invariant Gaussian kernel: $\langle \phi(\mathbf{z}_i), \phi(\mathbf{z}_j) \rangle \approx k(\mathbf{z}_i - \mathbf{z}_j)$ in expectation \cite{rahimi2007random}. This means RFP tokens encode \emph{local contrast and edge structure}, patches with dissimilar content map to distant embeddings while destroying pixel-level detail needed for trivial copying. To reconstruct from a mixture of 25\% visible tokens and 75\% such kernel-distance-preserving projections, the encoder must learn representations capturing: (a)~high-frequency spatial boundaries (to delineate ARs from quiet Sun), (b)~cross-modal correlations (to recover HMI magnetic structure from correlated AIA thermal emission), and (c)~multi-scale morphological context. These are precisely the features AR segmentation requires.

\section{Representation-quality probes}
Beyond task-specific evaluation, we perform two model-agnostic representation probes on the frozen encoder to characterize the \emph{geometry} of the learned feature space.

\textit{(i) Effective rank.} 
We compute the effective rank
$r_{\text{eff}} = \exp\!\bigl(-\sum_i \bar{\sigma}_i \log \bar{\sigma}_i\bigr)$
(where $\bar{\sigma}_i = \sigma_i / \sum_j \sigma_j$ are the normalised singular values)
of 50\,K encoder tokens per modality.
Table~\ref{tab:effrank} reports the results.
The encoder uses $\sim$120--160 of its 1024 dimensions meaningfully (12--15\,\%), indicating a well-structured, non-degenerate representation that is neither collapsed nor diffuse.
Crucially, the per-modality variation is \emph{physically consistent}:
HMI magnetograms ($r_{\text{eff}} \!=\! 152$--$158$) require more effective dimensions than AIA EUV channels ($121$--$147$), reflecting the richer spatial complexity of vector magnetic-field data.
The Dopplergram channel (\texttt{hmi\_v}, $127$) is notably lower, consistent with its smoother large-scale velocity patterns.
The 1600\,\AA\ continuum (\texttt{aia1600}, $121$) has the lowest rank, matching its less structured upper-photosphere emission.
The global effective rank ($144.5$) lies \emph{within} the per-modality range rather than exceeding it, demonstrating that different modalities are mapped into significantly overlapping subspaces - evidence of learned cross-modal structure rather than independent per-modality encoding.

\begin{table}[!h]
\centering\small
\caption{Effective rank of frozen encoder embeddings ($D\!=\!1024$).}
\label{tab:effrank}
\begin{tabular}{lcc|lcc} 
\toprule
\textbf{Modality} & $r_{\text{eff}}$ & \textbf{\%\,D} &
\textbf{Modality} & $r_{\text{eff}}$ & \textbf{\%\,D} \\
\midrule
aia94   & 147.3 & 14.4 & hmi\_bx  & 153.5 & 15.0 \\
aia131  & 138.2 & 13.5 & hmi\_by  & 152.9 & 14.9 \\
aia171  & 133.5 & 13.0 & hmi\_bz  & 156.1 & 15.2 \\
aia193  & 141.8 & 13.8 & hmi\_m   & 158.0 & 15.4 \\
aia211  & 146.1 & 14.3 & hmi\_v   & 127.3 & 12.4 \\
aia304  & 134.5 & 13.1 & \multicolumn{3}{c}{} \\
aia336  & 134.0 & 13.1 & \textbf{global} & \textbf{144.5} & \textbf{14.1} \\
aia1600 & 121.1 & 11.8 & \multicolumn{3}{c}{} \\ 
\bottomrule    
\end{tabular}  
\end{table}

\begin{figure}[!h]
    \centering  
    \includegraphics[width=0.99\linewidth]{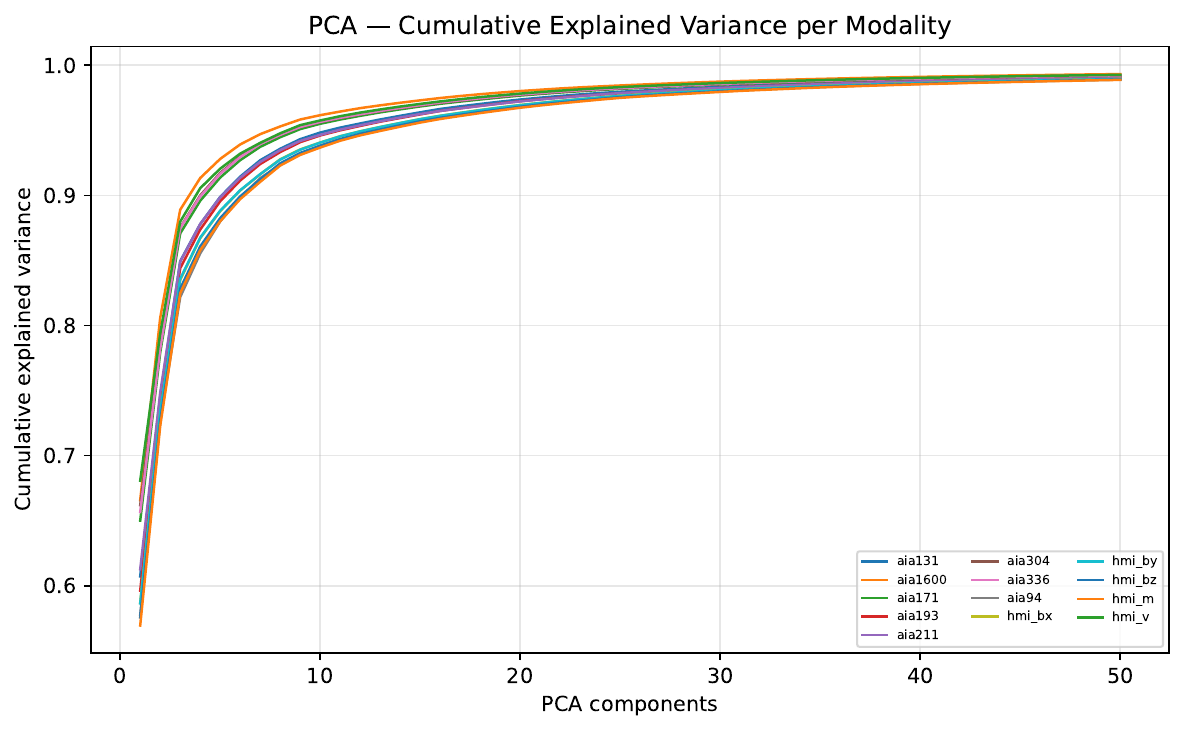} 
    \caption{Explained variance as a function of the number of principal components.} 
    \label{fig:explained-variance} 
\end{figure}

\begin{figure}[p] 
        \centering   
        \includegraphics[width=\linewidth]{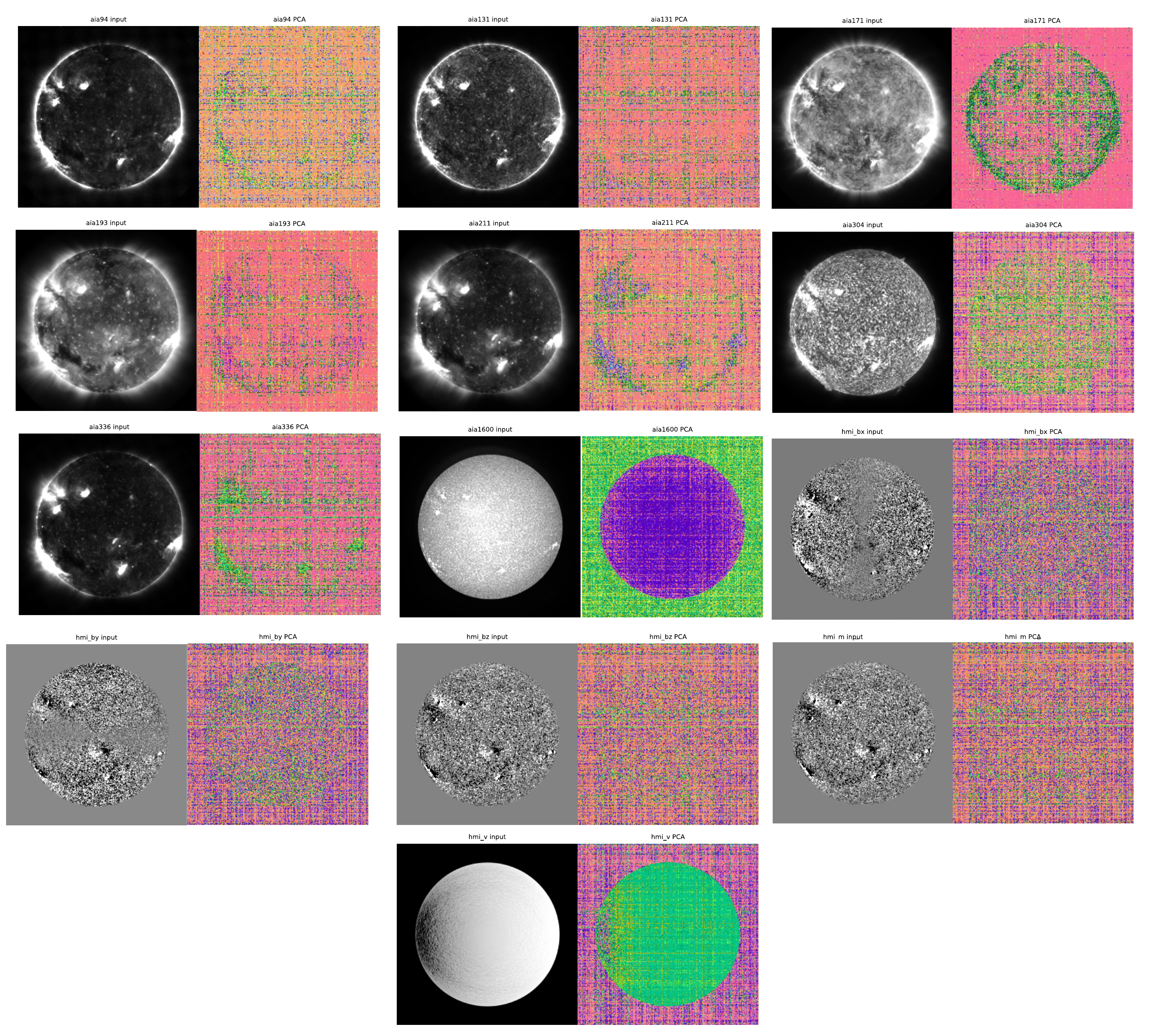}
        \captionof{figure}{PCA visualization of frozen encoder embeddings. We fit a single 3-component PCA on 500k tokens pooled across all 13 modalities and map the three components to RGB at each spatial patch location. No training is involved; this is a zero-shot probe of the pretrained representation. Active regions and limb structure appear as spatially coherent color clusters across both AIA and HMI channels, indicating that the shared encoder aligns physically distinct measurements into a common latent geometry.}
        \label{fig:pca-sample-000}  
\end{figure}

\textit{(ii) PCA visualization.}  
We probe the encoder's latent geometry by fitting a 3-component PCA on 500\,K tokens pooled across all 13 modalities at zero masking, so the encoder sees every channel through full cross-modal attention.   
The resulting spatial maps in Figure~\ref{fig:pca-sample-000} show that a single PCA basis, fitted jointly rather than per-channel, recovers physically meaningful spatial organization for both AIA and HMI. Although the encoder is shared across all modalities, it could in principle partition its embedding space into disjoint per-channel subspaces. The fact that a single 3-component PCA fitted jointly produces spatially coherent maps for channels measuring fundamentally different physics, i.e.  coronal thermal emission, photospheric magnetic fields, and plasma velocity, shows that the encoder instead maps co-located physical structure into common latent directions.

The cumulative explained-variance curves in Figure~\ref{fig:explained-variance} show a clear split: the first 10 components capture roughly 85--90\,\% of variance for AIA but only 75--80\,\% for HMI, reflecting the higher intrinsic dimensionality of vector magnetic-field data. This ordering matches the effective-rank analysis in Table~\ref{tab:effrank} and provides independent confirmation that the representation allocates capacity according to the physical complexity of each modality.

\begin{figure}[t]
\centering
\includegraphics[width=0.99\linewidth]{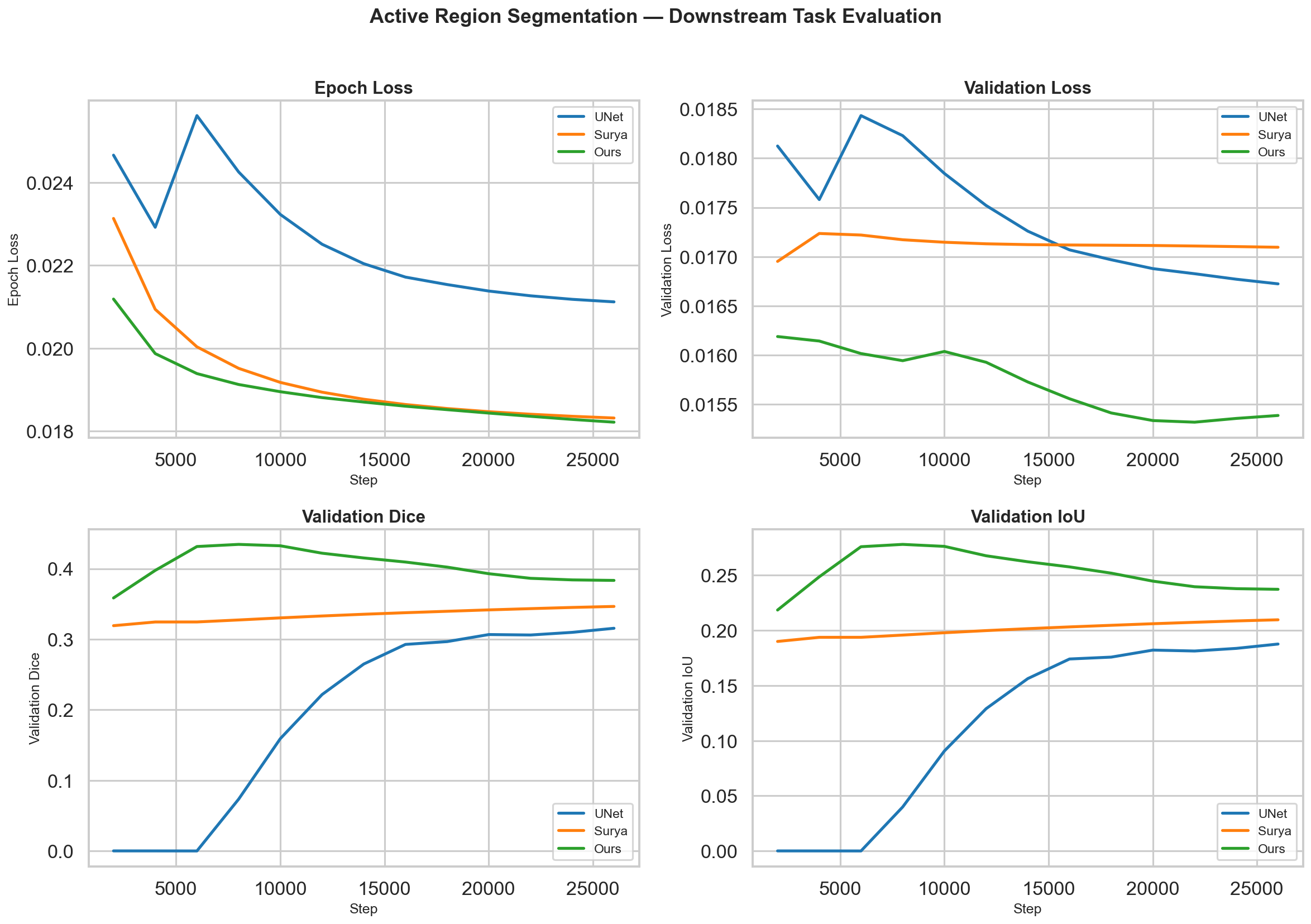}
\caption{AR segmentation training and validation curves for U-Net, Surya and our model from a single-seed exploratory run that predates the multi-seed protocol of Table~\ref{tab:AR_segmentation}; absolute values are therefore not comparable to that table.} 
\label{fig:downstream_comparisons}   
\end{figure}

Figure~\ref{fig:downstream_comparisons} shows the training dynamics of an earlier single-seed AR segmentation run. Our frozen encoder yields non-trivial Dice from the first evaluation, whereas U-Net produces near-zero predictions for the first $\sim$6{,}000 steps, consistent with pretraining capturing structured spatial dependencies before any task supervision.

Taken together, the downstream segmentation (Table \ref{tab:AR_segmentation},  
as well as Figure \ref{fig:combined_results}, 
effective-rank analysis (Table~\ref{tab:effrank}), and PCA visualisations provide three complementary lines of evidence that the encoder learns structured, physically grounded, and task-transferable representations.

\section{Training Dynamics: EVE Single-Channel Probing}
  \label{app:eve_curves}  

\begin{figure}[!h] 
  \centering
  \includegraphics[width=\linewidth]{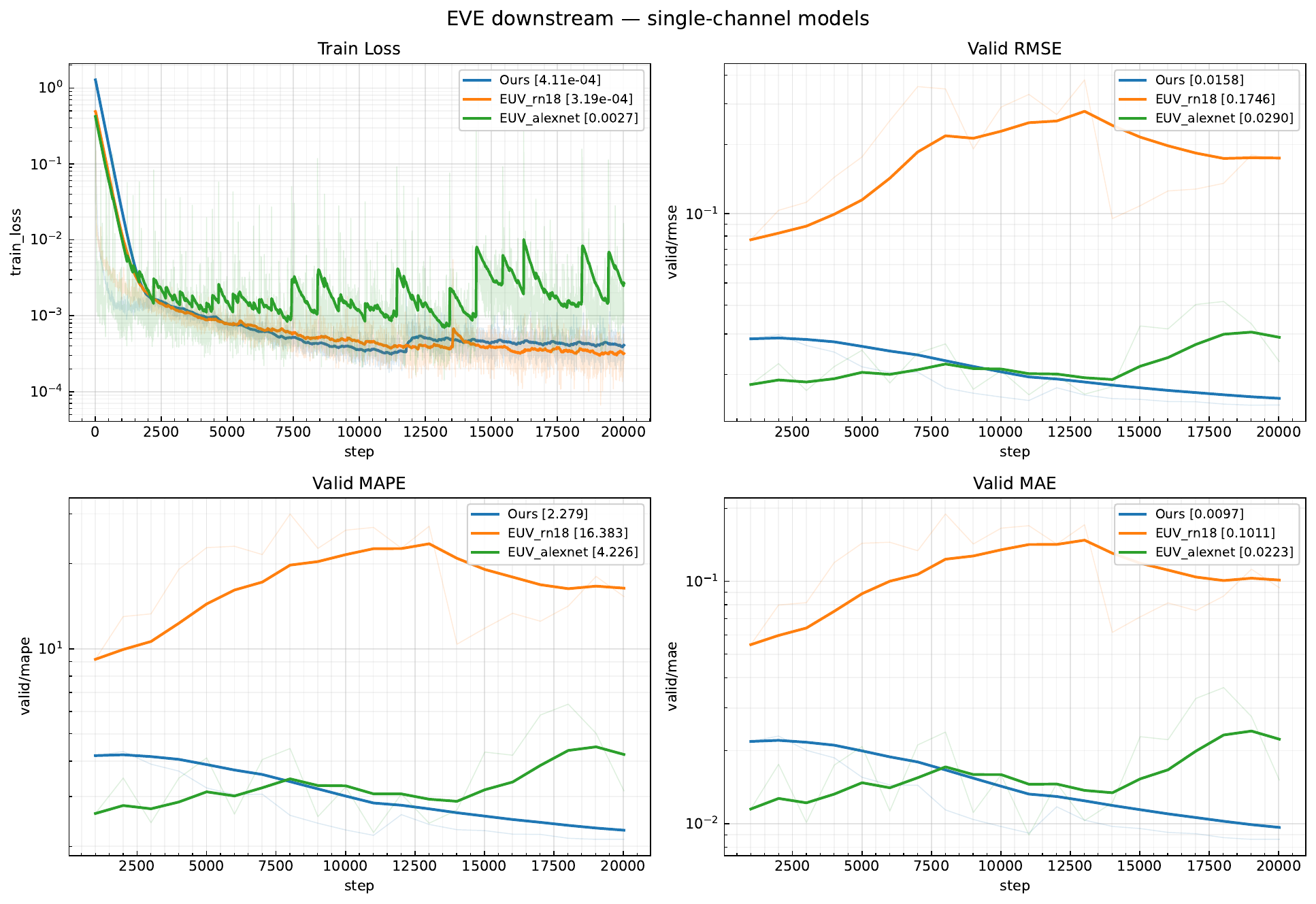}
  \caption{EVE prediction downstream task training curves (single-channel input). Faint
  lines are raw step-level values; bold lines are smoothed. The final values
  are shown in the legend. Our frozen-encoder + Perceiver-style head (blue)
  improves monotonically on every validation metric, whereas
  end-to-end CNNs (orange, green) trained on the same input degrade or plateau.}
  \label{fig:eve_curves}
  \end{figure}

  Figure~\ref{fig:eve_curves} reports training loss and the three validation
  metrics (RMSE, MAPE, MAE) over 20\,k optimizer steps for our model,
  ResNet-18 and AlexNet, all trained from the same single AIA\,94
  input. These curves come from a single-seed exploratory run that predates
  the multi-seed protocol of Table~\ref{tab:eve_results}, so their absolute
  values are not comparable to that table; we include them for the
  qualitative training behaviour they reveal.

  Three behaviours are worth highlighting:   

  \textbf{Generalization gap.} EUV\_rn18 reaches the \emph{lowest} train
  loss of all three models ($3.19{\times}10^{-4}$ vs.\ our
  $4.11{\times}10^{-4}$), yet its validation RMSE, MAPE, and MAE all
  \emph{grow} after $\sim$\,2.5\,k steps and end up an order of magnitude
  worse than ours. This is a typical instance of overfitting: with the entire backbone
  trainable from scratch, the ResNet memorizes the training distribution
  and fails to generalize. Our encoder is frozen, so only the
  Perceiver-style head is fit, and the validation curves descend smoothly
  throughout training without any divergence.

  \textbf{Training stability.} EUV\_alexnet exhibits large periodic spikes
  in train loss (visible from $\sim$\,5\,k steps onward) and its validation
  metrics drift upward in the second half of training. The instability is
  consistent with end-to-end training of a small-capacity convolutional
  backbone on a high-dimensional ($1343$-d) regression target. Our model
  shows no such spikes -- the head sees a fixed, well-conditioned latent
  space and behaves like a linear-probe-style optimization problem.

  \textbf{Headroom.} At step $20$\,k our validation curves are still
  descending on every metric, while both baselines have either plateaued
  (EUV\_alexnet) or are diverging (EUV\_rn18). The reported numbers in
  Table~\ref{tab:eve_results} are therefore a conservative estimate of the
  gap between our model and the baselines.

  Together, these curves support the central claim we present in
  Section~\ref{sec:results}: the gains over end-to-end CNN regressors come from
  the quality of the pretrained representation, not from extra capacity in
  the regression head, since the head is exposed to the same target with
  the same optimizer and schedule and simply has fewer parameters to fit.

  \label{app:eve_qualitative}

\begin{figure}[!h]     
  \centering 
  \includegraphics[width=\linewidth]{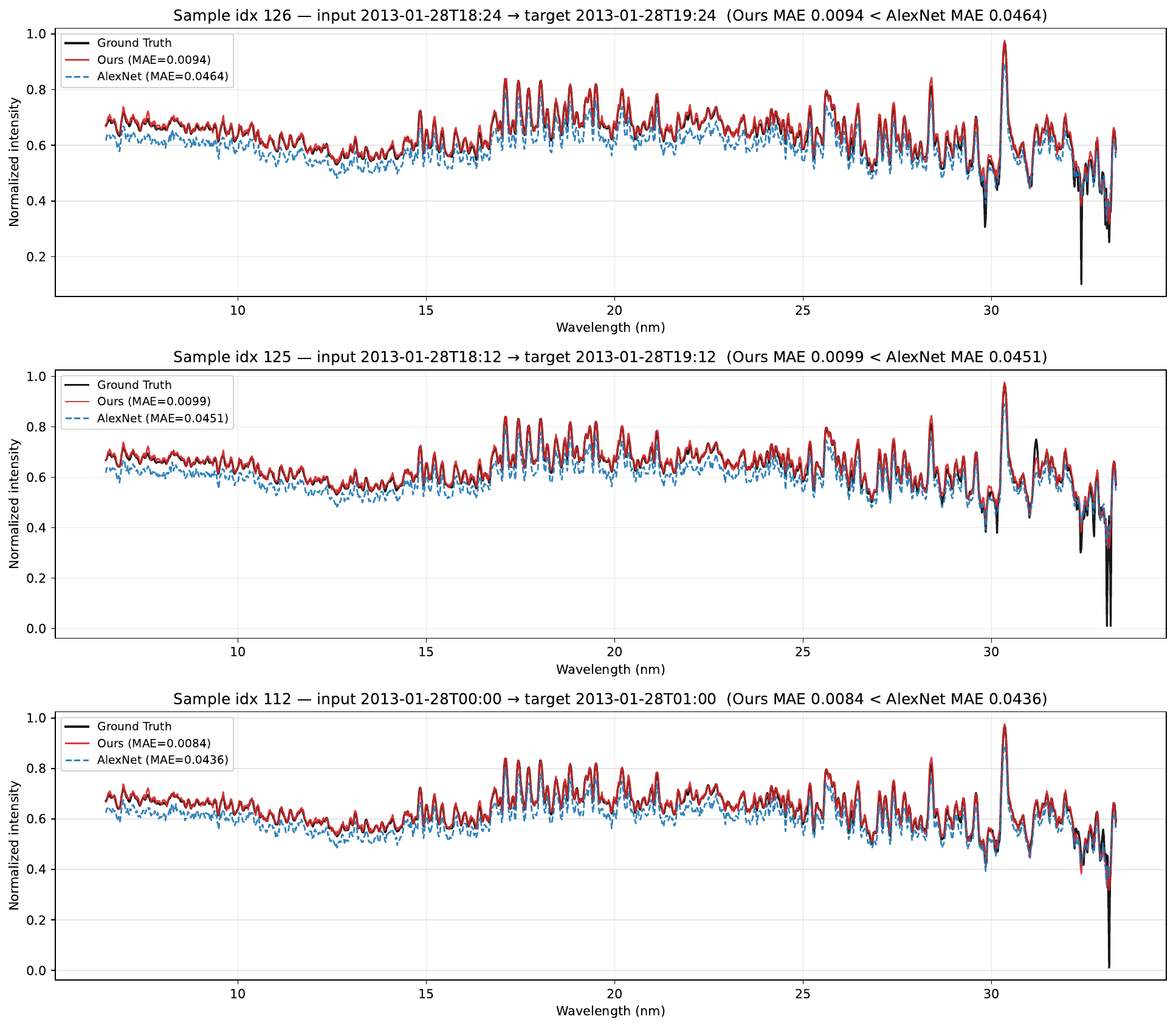}
  \caption{Predicted EVE spectra (\,$\sim$\,6.5--33.3\,nm\,) for three
  consecutive test samples on 2013-01-28, plotted against the ground truth.
  Our model (red) is overlaid with the AlexNet baseline (blue dashed) and
  the EVE measurement (black). The per-sample MAE is shown in the legend.}
  \label{fig:eve_qualitative}
  \end{figure}
   \textbf{Qualitative EVE Spectra Results.} Figure~\ref{fig:eve_qualitative} shows three representative one-hour-ahead
  predictions from the test split. Our model recovers both the
  \emph{shape} and the \emph{absolute level} of the spectrum, tracking the
  strong coronal line complex around $17$--$20$\,nm
  (Fe\,\textsc{ix--xii}), the Fe\,\textsc{xv} peak near $28.4$\,nm, and the
  dominant He\,\textsc{ii} Lyman-$\alpha$ line at $30.4$\,nm, as well as
  the deep absorption-like minima beyond $32$\,nm. Per-sample MAE is
  $0.008$--$0.010$, essentially indistinguishable from the ground truth at
  plotting resolution. The AlexNet baseline produces a systematically
  under-predicted 
  smoothed envelope: it captures the broad shape but
  misses the fine line peaks and the absolute irradiance level, yielding
  $4$--$5{\times}$ higher MAE on the same samples ($0.044$--$0.046$). This
  qualitative behaviour, i.e. the preservation of physically meaningful spectral
  features rather than a low-frequency fit, is what drives the    
  quantitative gap reported in Table~\ref{tab:eve_results}, and this is
  also consistent with the smooth monotonic validation curves in
  Figure~\ref{fig:eve_curves}.

\newpage   

\section{MAE vs.\ Fourier-MAE on SDO Data}\label{sec:appendixmae}\label{sec:rfp_results}      

\begin{figure*}[!h] 
    \centering   
    \includegraphics[width=0.92\textwidth, keepaspectratio]{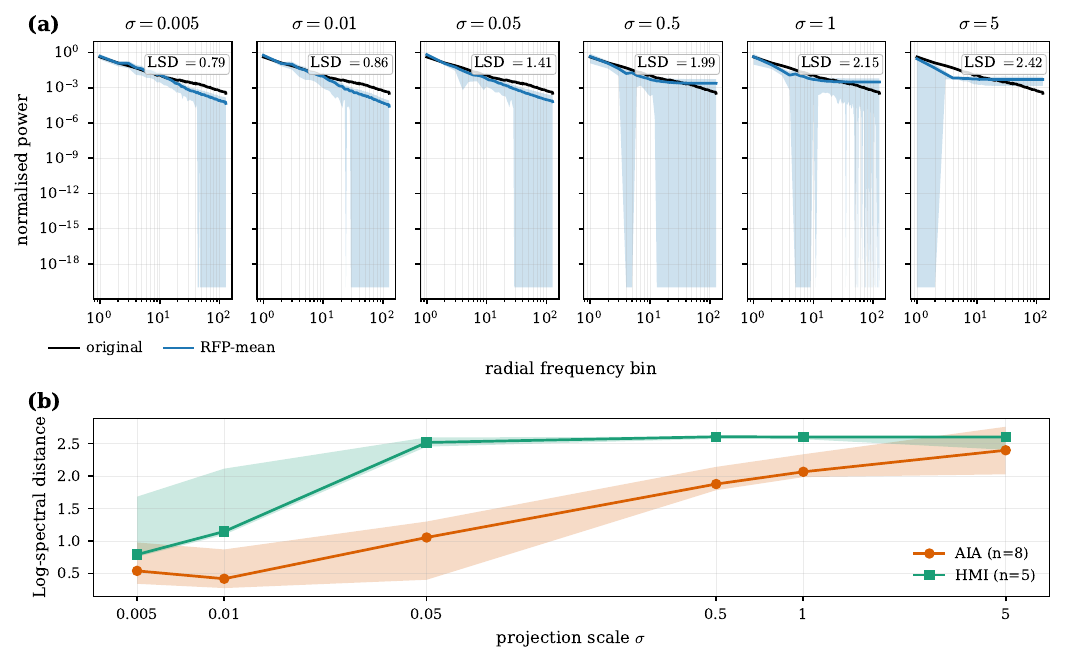}
    \caption{Spectral analysis of RFP representations across six projection scales $\sigma \in \{0.005, 0.01, 0.05, 0.5, 1, 5\}$ on the full $13$-channel SDO dataset.
    \textbf{(a)} Top strip, one log--log subplot per $\sigma$. Each panel shows the L1-normalised radial 2D power spectral density (PSD) of the patch-mean image, averaged over all $8$~samples~$\times$~$13$~channels~$=104$ (sample, channel) pairs. \emph{Black} curve: original image PSD; \emph{blue} curve: RFP-mean image PSD; \emph{shaded blue band}: $\pm 1$~standard deviation of the RFP curve over the $104$-curve population (it captures how much the RFP-mean spectrum varies across samples and channels at this $\sigma$, not a confidence interval). At $\sigma=0.005$ the RFP curve tracks the original almost exactly (LSD~$\approx 0.79$). As $\sigma$ grows, the per-patch mean of $[\sin(2\pi B z_i), \cos(2\pi B z_i)]$ collapses toward zero in expectation while higher-frequency components of $B$ dominate the variance, so the RFP curve flattens. Because both curves are L1-normalised, this manifests as a crossover: the RFP spectrum lies \emph{below} the original at low radial frequencies (less concentrated low-frequency mass) and \emph{above} it at high frequencies (more diffuse high-frequency mass). Here, the visual story of the $\sigma$ ablation is therefore not a transition from signal to noise but a redistribution of spectral mass from low to high radial frequency that the encoder can still exploit.
    \textbf{(b)} Log-spectral distance (LSD) between the original and RFP radial PSDs as a function of $\sigma$, aggregated by modality. Lines are the median across channels, shaded bands are the inter-quartile range across channels (\emph{not} a confidence interval), separately for AIA ($n=8$ channels) and HMI ($n=5$ channels). LSD increases monotonically from $\approx 0.79$ at $\sigma=0.005$ to $\approx 2.42$ at $\sigma=5$ and saturates beyond $\sigma \approx 0.5$. The HMI band can appear one-sided at small $\sigma$ because the per-channel LSD distribution is right-skewed: most components (\texttt{hmi\_v}, \texttt{hmi\_bx}, \texttt{hmi\_by}) sit at low LSD while \texttt{hmi\_m} pulls the upper quartile up, and with only five HMI channels the median can coincide with $Q_1$. This is a small-$N$ skew of the channel-level summary, not a plotting artefact.}           
    \label{fig:rfp_new}           
\end{figure*}

\begin{figure*}[!h]                
\centering     
\includegraphics[width=0.75\textwidth, keepaspectratio]{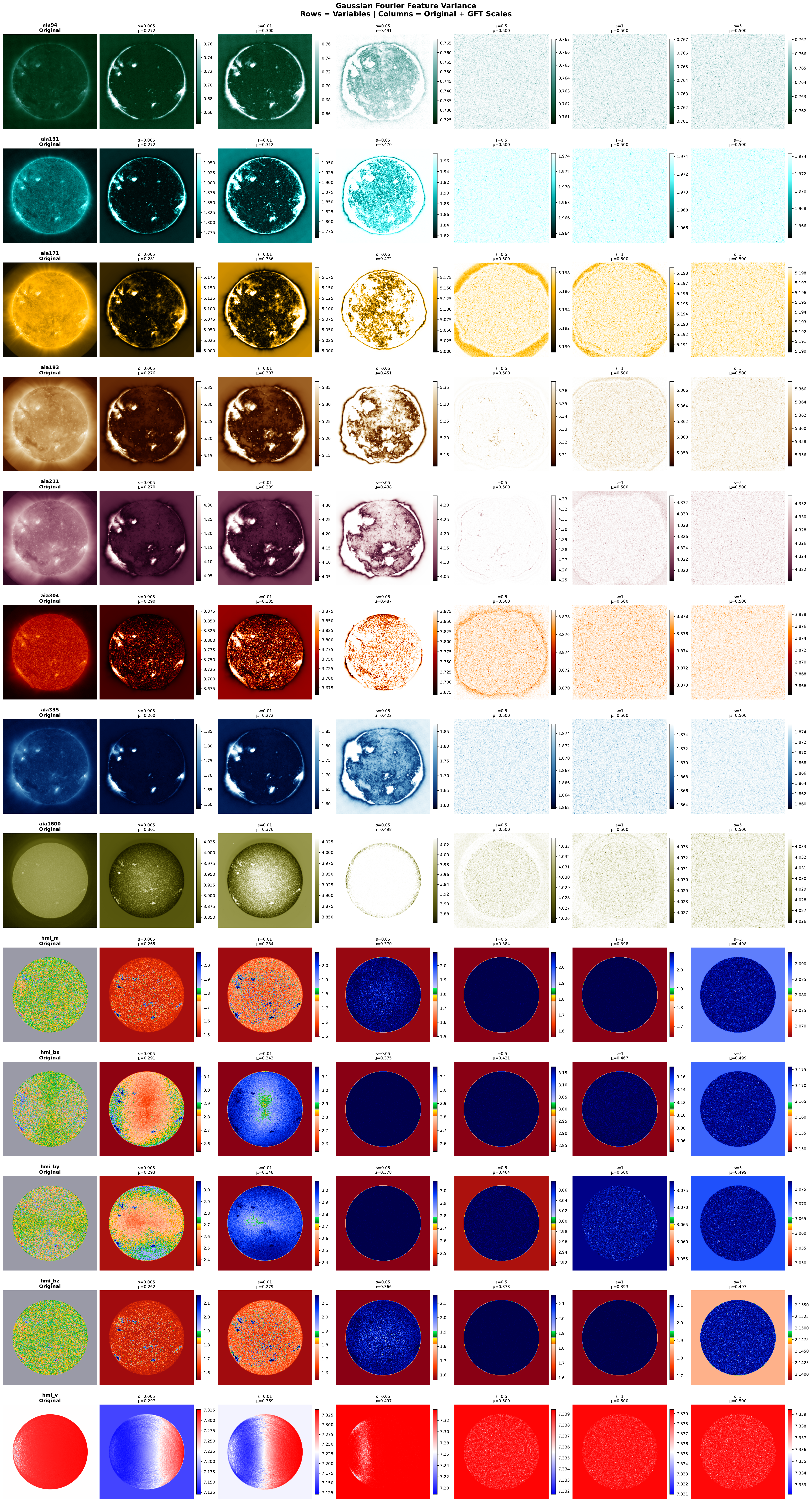}    
\caption{Visualization of Random Fourier Projection (RFP) features computed from SDO AIA and HMI data under varying projection scales $\sigma \in \{0.005, 0.01, 0.05, 0.5, 1, 5\}$, illustrating the effect of frequency bandwidth on the resulting representations.}    
\label{fig:gft_variance}           
\end{figure*}

\paragraph{Fourier-based MAE.} 
To isolate the effect of replacing hard masking with frequency-based views, we implement a modified Masked Autoencoder (MAE), referred to as \texttt{FourierMAE}. Unlike standard MAE, which discards a large fraction of tokens to create an information bottleneck, FourierMAE replaces masked tokens with fixed Random Fourier Projection (RFP) features, preserving a structured but non-invertible view of the masked content.   
In Figure \ref{fig:gft_variance} (as well as in Figure~\ref{fig:rfp_new}), we present the RFP features on SDO data that our multi-modal heliophysics foundation model uses.

Given an input image divided into patches, we sample a random mask with ratio $r$. Visible patches are embedded using a standard linear projection, while masked patches are mapped to Fourier features. For a flattened patch vector $z_i$, the Fourier-based embedding is defined as
\begin{equation}
e_i^{\mathrm{rfp}} = [\sin(2\pi z_i B), \cos(2\pi z_i B)],
\end{equation}
where $B \sim \mathcal{N}(0, \sigma^2 I)$ is sampled once at initialization. This mapping removes exact pixel information while retaining frequency-dependent structure, preventing trivial reconstruction pathways.

The scale $\sigma$ controls the frequency bandwidth of the projection. We fix $\sigma=10$ in all experiments, yielding Fourier perturbations comparable in magnitude to the intrinsic variability of SDO observations. With this formulation, the model reconstructs masked regions by integrating visible spatial tokens with their corresponding frequency-domain views.

We compare Fourier-MAE and MAE on SDO AIA and HMI data.  
Both models share the same ViT backbone, patch size $16\times16$, 75\% masking ratio, optimizer, and scheduler; the \emph{only} difference is whether non-visible tokens are dropped (MultiMAE) or replaced with fixed Random Fourier Projections (RFT). Both are trained for 50k steps on the full 13-channel SDO dataset at native $4096\times4096$ resolution.

\begin{figure}[t] 
    \centering   
    \includegraphics[width=0.99\linewidth]{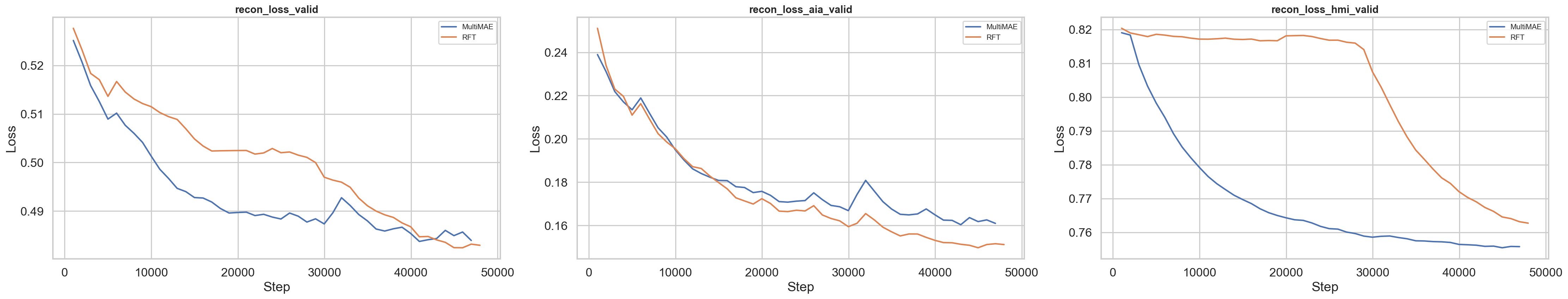}
    \caption{Comparison of RFT method and MultiMAE on AIA and HMI SDO data.} 
    \label{fig:rft-vs-multimae}    
\end{figure}

\paragraph{Large $\sigma$ is a learnable bottleneck, not pure noise.} Figure~\ref{fig:rfp_new} quantifies how much of the original spatial structure survives the RFP map at six values of $\sigma$ and exposes two distinct regimes. At $\sigma \leq 0.05$, the RFP-mean image carries the same low-frequency envelope as the original (LSD~$<1$, panel~b) and the two radial spectra are nearly indistinguishable (panel~a). For larger $\sigma \in \{0.5, 1, 5\}$, the LSD saturates at $\approx 2$--$2.4$, but panel~(a) shows the RFP spectrum is \emph{not} flat: spectral mass migrates from low to high radial frequency rather than disappearing, producing a clean low/high-frequency crossover with the original. The information ordering $0 = \mathcal{I}_{\text{drop}} \ll \mathcal{I}_{\text{RFP}}(\sigma{=}10) \ll \mathcal{I}_{\text{vis}}$ is therefore strict: the encoder cannot invert each token in isolation, but the cross-token spectral structure is rich enough to drive fast convergence rather than stalling on random targets. HMI lies systematically above AIA in panel~(b) at small $\sigma$, consistent with its richer high-frequency content (vector magnetic structure); the gap closes by $\sigma \geq 1$ where both modalities are in the saturated regime, which is precisely where we operate ($\sigma{=}10$) and which mirrors the AIA-then-HMI convergence ordering observed in Figure~\ref{fig:rft-vs-multimae}.

 {(1) RFT achieves lower final validation loss across all modalities.} At convergence, RFT yields lower reconstruction error on total, AIA, and HMI losses. The loss slope remains steeper at 50k steps, indicating the gap would widen with additional compute.

 {(2) A harder pretext task produces richer representations.} In MultiMAE, 75\% of tokens are dropped entirely, the decoder must hallucinate content from spatial neighbors. In RFT, every masked token carries a non-invertible Fourier projection that preserves coarse frequency structure, while destroying fine spatial detail. If $\mathcal{I}_{\text{drop}}$ and $\mathcal{I}_{\text{RFP}}$ denote the mutual information between the masked representation and the original patch, then $0 = \mathcal{I}_{\text{drop}} < \mathcal{I}_{\text{RFP}} < \mathcal{I}_{\text{vis}}$. This places RFP in a regime where the encoder must fuse heterogeneous views rather than relying on spatial interpolation aligned with the multi-view information bottleneck principle \cite{federici2020, tian2020}. 

 {(3) Faster convergence from denser gradient signal.} Every token, visible or Fourier-projected, contributes a gradient to the encoder in RFT, whereas MultiMAE's dropped tokens contribute nothing during the forward pass during training. At 75\% masking rate, this effectively increases the useful training signal per step by $4\times$.

 {(4) Sequential modality convergence reveals physical structure.} AIA converges first (center panel), followed by HMI (right panel), mirroring the underlying physics: AIA's 8 EUV/UV channels share strong thermal cross-correlations (i.e. see also Figure~\ref{fig:missingmod}), while HMI vector magnetic components are largely orthogonal. RFT \emph{accelerates} HMI convergence, indicating that the Fourier tokens provide important cross-modal cues, especially valuable for harder modalities.

\section{Sensitivity Analysis for Visible Token Ratio}\label{sec:appevisitoken} 

We have trained matched models at different Visible Token Ratio $\rho = 0.25$ (75\% RFP tokens) and $\rho = 0.50$ (50\% RFP tokens) under identical conditions.

Both settings converge stably, confirming the model is not brittle to this hyperparameter. The $\rho{=}0.50$ model achieves lower absolute reconstruction loss, which is expected: with twice as many visible tokens the pretext task is strictly easier. However, lower reconstruction loss does not imply better downstream representations. The central insight from self-supervised learning is that harder pretext tasks those imposing tighter information bottlenecks produce more transferable features \cite{He2022, tian2020}.  
At $\rho = 0.25$, only one in four tokens retains full spatial fidelity, forcing the encoder to rely on cross-modal and cross-spatial integration for the remaining three-quarters.

Our downstream AR segmentation results,  
where the $\rho{=}0.25$ pretrained model achieves $61.1$ Dice with a frozen backbone, validate this reasoning: the tighter bottleneck produces features that are more linearly separable for dense prediction. We also note that $\rho = 0.25$ is consistent with the masking ratio found optimal in MAE \cite{He2022}  
and MultiMAE \cite{Bachmann2022}.  
The transient spikes visible in both curves correspond to timesteps containing high solar activity (X-class flares), which produce large reconstruction errors; both models recover identically, indicating robustness.

\newpage 

\newpage
\section{Detailed Analysis on Masking Rates and Channel Masking} \label{sec:missingmodality} 

In Tables \ref{tab:missing_modality_ssim75} and \ref{tab:ssim_mse_missingmod_0mask}, we present the SSIM and MSE evaluation results for our model. We use the Structural Similarity Index to measure reconstruction quality across different channels and masking scenarios. Table \ref{tab:missing_modality_ssim75} shows the results when one channel is fully removed and the others are masked at a $75\%$ rate, which adds to the findings in Figure \ref{fig:missingmod}. The omission of individual AIA channels (e.g., 94, 131, or 171\AA) results in only marginal increases in the average MSE, often staying within the $0.276$ to $0.278$ range (compared to $0.271$ with all modalities). The model effectively utilizes the high degree of physical redundancy inherent in multi-wavelength data.

Table \ref{tab:ssim_mse_missingmod_0mask} repeats this test without the spatial masking constraint to evaluate how the model captures cross-modality information. In these tables, columns represent specific channel values, while rows show which modality was removed. 

The results show that the average SSIM stays relatively stable regardless of the masking rate. AIA channels demonstrate high consistency between $0\%$ and $75\%$ masking, which indicates that the model uses cross-modal correlations to fill in missing spatial data. In contrast, masking HMI channels more significantly hurts the reconstruction of the dropped channel. When compared to Figure \ref{fig:combined_results},    
the MSE for individual HMI channels increases substantially when they are masked. Specifically, HMI\_m increases from $0.528$ to $0.735$, HMI\_bx from $0.867$ to $0.941$, HMI\_by from $0.894$ to $0.972$, and HMI\_bz from $0.524$ to $0.689$. The most significant change is in the velocity channel (HMI\_v), where MSE rises from $0.0241$ to $0.969$. Similarly, we find that removing the HMI\_v channel leads to the lowest average SSIM and highest MSE in both masking rates. However, its reconstruction stays resilient to spatial masking, with SSIM values of $0.6541$ at $0\%$ and $0.6565$ at $75\%$ masking. For the SDO AIA channels, the MSE increase is mostly below $0.05$, except for AIA 335, which increases by about $0.12$. 

In addition, the results in the main text in Figure~\ref{fig:missingmod} indicate that for the omission of individual AIA channels (e.g., 94, 131, or 171\AA), the remaining channels contain sufficient overlapping thermal information to reconstruct the missing channel.  
Conversely, the model is     
highly sensitive to the loss of HMI components, i.e. high error  
in HMI\_v reconstruction.

\begin{figure*}[t] 
    \centering
    \subfigure{
        \includegraphics[width=1\textwidth]{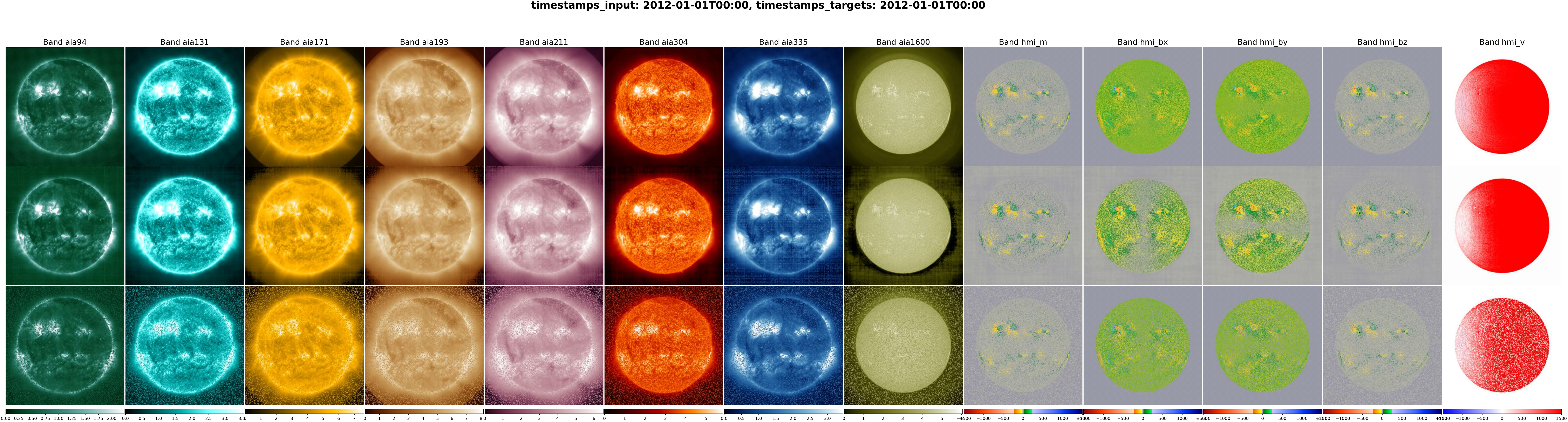}  
    }
    \hfill
    \subfigure{
        \includegraphics[width=1\textwidth]{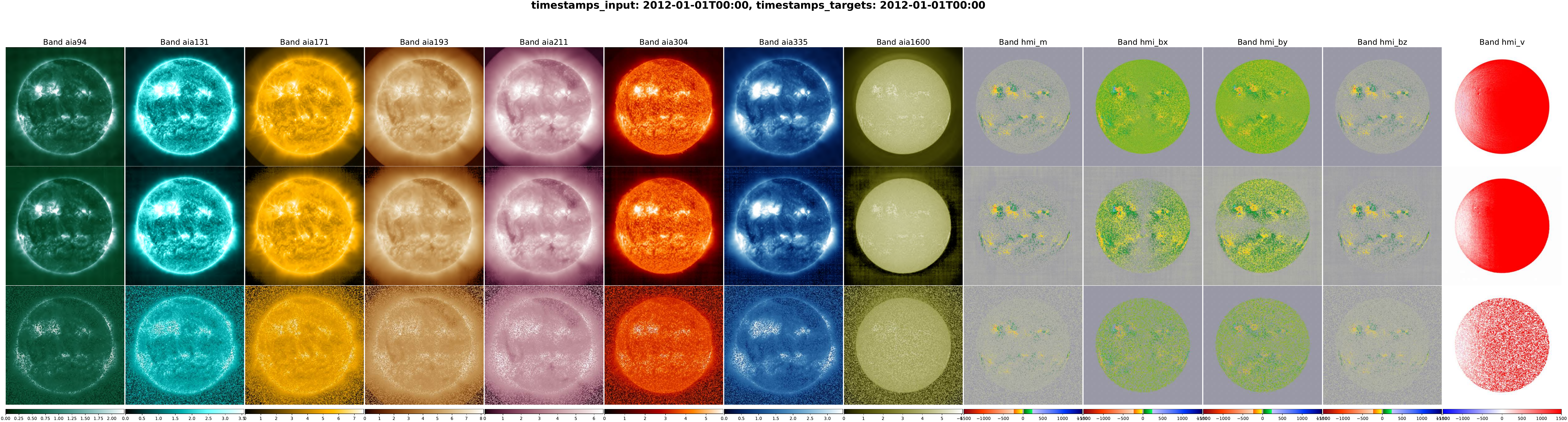} 
    }
    \hfill
    \subfigure{
        \includegraphics[width=1\textwidth]{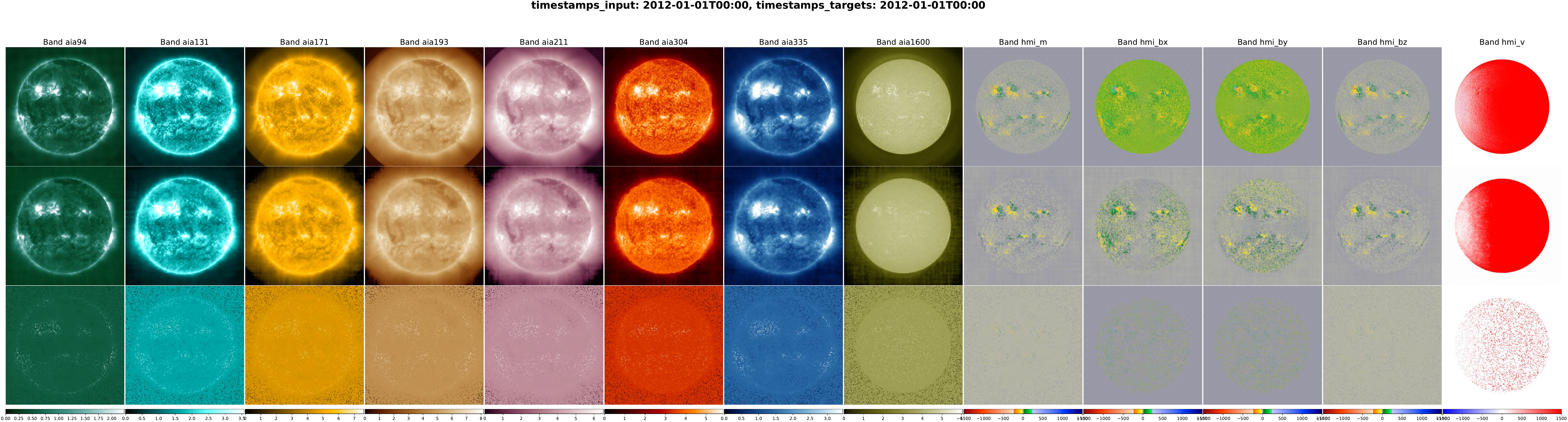}  
    }
    \caption{Zero-shot reconstruction with: $25\%$ masking (top 3 rows), $50\%$ masking (middle 3 rows), and $90\%$ masking (bottom 3 rows). For each of these three groups of images: Zero-shot reconstruction of all modalities, where top row in each group is target prediction; middle row is generated reconstruction; bottom row is input to the model.} 
    \label{fig:three_subfigs_row}   
\end{figure*}

These results are also qualitatively visible in Figure~\ref{fig:three_subfigs_row} (as well as in Figure \ref{fig:zer_shot_recon}), where we observe the reconstruction of all channels at different masking rates. In these figures, we observe that many of the relevant features are structurally visible even in $90\%$ masking rates (as observed by over $85\%$ SSIM), however, the scaling for HMI channels changes. We note that even when only $10\%$ of each channel is provided as input, the model is able to decode with high structural fidelity showing that cross-modal interactions are well encoded.  

\newpage      

\clearpage

\begin{table}[t]   
\centering
\caption{Reconstruction performance evaluation results with SSIM for the reconstruction quality across channels under different masking conditions. Each column in the table represents a specific channel's reconstruction accuracy in terms of SSIM, while each row corresponds to a masking scenario where the indicated channel was removed, other channels are masked at 75\%, complementing the results from Figure~\ref{fig:missingmod}.}
\label{tab:missing_modality_ssim75}
\vspace{4pt}  
\resizebox{\textwidth}{!}{
\begin{tabular}{lccccccccccccc|c}
\toprule
\textbf{Missing} & \textbf{AIA 94} & \textbf{AIA 131} & \textbf{AIA 171} & \textbf{AIA 193} & \textbf{AIA 211} & \textbf{AIA 304} & \textbf{AIA 335} & \textbf{AIA 1600} & \textbf{HMI\_m} & \textbf{HMI\_bx} & \textbf{HMI\_by} & \textbf{HMI\_bz} & \textbf{HMI\_v} & \textbf{Avg.} \\ \midrule
AIA 94 & 0.9728 & 0.9817 & 0.9887 & 0.9940 & 0.9846 & 0.9681 & 0.9888 & 0.9837 & 0.9376 & 0.8648 & 0.8605 & 0.9423 & 0.9927 & 0.9585 \\
AIA 131 & 0.9775 & 0.9752 & 0.9873 & 0.9945 & 0.9858 & 0.9673 & 0.9892 & 0.9838 & 0.9374 & 0.8648 & 0.8604 & 0.9422 & 0.9926 & 0.9583 \\
AIA 171 & 0.9764 & 0.9805 & 0.9704 & 0.9947 & 0.9852 & 0.9685 & 0.9896 & 0.9838 & 0.9377 & 0.8648 & 0.8604 & 0.9424 & 0.9926 & 0.9575 \\
AIA 193 & 0.9756 & 0.9820 & 0.9892 & 0.9814 & 0.9848 & 0.9682 & 0.9891 & 0.9838 & 0.9375 & 0.8648 & 0.8604 & 0.9424 & 0.9926 & 0.9578 \\
AIA 211 & 0.9767 & 0.9822 & 0.9893 & 0.9939 & 0.9847 & 0.9684 & 0.9889 & 0.9838 & 0.9376 & 0.8648 & 0.8604 & 0.9423 & 0.9926 & 0.9589 \\
AIA 304 & 0.9766 & 0.9822 & 0.9894 & 0.9945 & 0.9854 & 0.9463 & 0.9893 & 0.9838 & 0.9368 & 0.8648 & 0.8604 & 0.9423 & 0.9926 & 0.9573 \\
AIA 335 & 0.9766 & 0.9818 & 0.9892 & 0.9946 & 0.9837 & 0.9679 & 0.9749 & 0.9837 & 0.9374 & 0.8649 & 0.8604 & 0.9422 & 0.9927 & 0.9577 \\
AIA 1600 & 0.9769 & 0.9819 & 0.9893 & 0.9949 & 0.9869 & 0.9677 & 0.9892 & 0.9792 & 0.9366 & 0.8644 & 0.8600 & 0.9404 & 0.9925 & 0.9585 \\
HMI\_bx  & 0.9769 & 0.9824 & 0.9894 & 0.9949 & 0.9868 & 0.9681 & 0.9895 & 0.9834 & 0.9319 & 0.8468 & 0.8572 & 0.9366 & 0.9926 & 0.9566 \\
HMI\_by  & 0.9768 & 0.9824 & 0.9895 & 0.9947 & 0.9854 & 0.9682 & 0.9893 & 0.9834 & 0.9334 & 0.8613 & 0.8406 & 0.9373 & 0.9927 & 0.9565 \\
HMI\_bz  & 0.9768 & 0.9824 & 0.9896 & 0.9946 & 0.9850 & 0.9680 & 0.9889 & 0.9832 & 0.9244 & 0.8551 & 0.8488 & 0.9286 & 0.9927 & 0.9552 \\
HMI\_m   & 0.9771 & 0.9823 & 0.9895 & 0.9948 & 0.9859 & 0.9679 & 0.9893 & 0.9836 & 0.9205 & 0.8581 & 0.8545 & 0.9312 & 0.9925 & 0.9559 \\
HMI\_v   & 0.9771 & 0.9824 & 0.9895 & 0.9948 & 0.9850 & 0.9681 & 0.9893 & 0.9838 & 0.9377 & 0.8648 & 0.8603 & 0.9425 & 0.6565 & 0.9332 \\ \bottomrule
\end{tabular}
}
\end{table}

\begin{table}[tb!]
\centering
\caption{Reconstruction performance evaluation results using SSIM and MSE, when $0\%$ masking is used, for the reconstruction quality across channels under different masking conditions. Each column in the table represents a specific channel's reconstruction accuracy in terms of SSIM and MSE in their respective tables, while each row corresponds to a masking scenario where the indicated channel was removed. Other channels are not masked.}
\label{tab:ssim_mse_missingmod_0mask}
\vspace{4pt}  
\resizebox{\textwidth}{!}{
\begin{tabular}{lccccccccccccc|c}
\toprule 
& \multicolumn{14}{c}{\textbf{SSIM}} \\ \cmidrule(l){2-15}
\textbf{Missing} & AIA 94 & AIA 131 & AIA 171 & AIA 193 & AIA 211 & AIA 304 & AIA 335 & AIA 1600 & HMI $ M$ & HMI $ Bx$ & HMI $ By$ & HMI $ Bz$ & HMI $ V$ & SSIM Avg. \\
\hline
AIA 094  & 0.9705 & 0.9792 & 0.9951 & 0.9970 & 0.9906 & 0.9929 & 0.9742 & 0.9909 & 0.9558 & 0.8713 & 0.8872 & 0.9601 & 0.9875 & 0.9656 \\
AIA 131  & 0.9690 & 0.9732 & 0.9953 & 0.9976 & 0.9900 & 0.9928 & 0.9561 & 0.9901 & 0.9543 & 0.8716 & 0.8891 & 0.9588 & 0.9878 & 0.9635 \\
AIA 171  & 0.9707 & 0.9787 & 0.9477 & 0.9976 & 0.9910 & 0.9929 & 0.9656 & 0.9905 & 0.9556 & 0.8702 & 0.8897 & 0.9597 & 0.9850 & 0.9611 \\
AIA 193  & 0.9725 & 0.9803 & 0.9952 & 0.9809 & 0.9882 & 0.9926 & 0.9661 & 0.9905 & 0.9554 & 0.8703 & 0.8892 & 0.9594 & 0.9874 & 0.9637 \\
AIA 211  & 0.9707 & 0.9794 & 0.9954 & 0.9974 & 0.9749 & 0.9925 & 0.9554 & 0.9905 & 0.9552 & 0.8703 & 0.8886 & 0.9592 & 0.9864 & 0.9628 \\
AIA 304  & 0.9720 & 0.9789 & 0.9958 & 0.9976 & 0.9905 & 0.9297 & 0.9637 & 0.9902 & 0.9560 & 0.8702 & 0.8893 & 0.9600 & 0.9869 & 0.9601 \\
AIA 336  & 0.9691 & 0.9764 & 0.9956 & 0.9975 & 0.9894 & 0.9930 & 0.9617 & 0.9901 & 0.9555 & 0.8706 & 0.8886 & 0.9595 & 0.9856 & 0.9640 \\
AIA 1600 & 0.9746 & 0.9753 & 0.9942 & 0.9975 & 0.9887 & 0.9917 & 0.9635 & 0.9699 & 0.9558 & 0.8694 & 0.8890 & 0.9595 & 0.9864 & 0.9627 \\
HMI $M$  & 0.9719 & 0.9770 & 0.9955 & 0.9979 & 0.9927 & 0.9928 & 0.9792 & 0.9898 & 0.9299 & 0.8662 & 0.8883 & 0.9574 & 0.9843 & 0.9633 \\
HMI $ Bx$ & 0.9712 & 0.9782 & 0.9948 & 0.9977 & 0.9912 & 0.9923 & 0.9728 & 0.9898 & 0.9541 & 0.8593 & 0.8878 & 0.9568 & 0.9854 & 0.9640 \\
HMI $ By$ & 0.9704 & 0.9793 & 0.9952 & 0.9978 & 0.9923 & 0.9924 & 0.9757 & 0.9901 & 0.9547 & 0.8705 & 0.7555 & 0.9583 & 0.9869 & 0.9553 \\
HMI $ Bz$ & 0.9714 & 0.9790 & 0.9956 & 0.9978 & 0.9919 & 0.9927 & 0.9766 & 0.9903 & 0.9500 & 0.8687 & 0.8983 & 0.9338 & 0.9869 & 0.9641 \\
HMI $ V$  & 0.9666 & 0.9803 & 0.9941 & 0.9937 & 0.9846 & 0.9911 & 0.9375 & 0.9910 & 0.9562 & 0.8705 & 0.8900 & 0.9602 & 0.6541 & 0.9361 \\
\\ \bottomrule
\end{tabular}
}

\resizebox{\textwidth}{!}{
\begin{tabular}{lccccccccccccc|c}
\toprule
& \multicolumn{14}{c}{\textbf{MSE}} \\ \cmidrule(l){2-15}
\textbf{Missing} & AIA 94 & AIA 131 & AIA 171 & AIA 193 & AIA 211 & AIA 304 & AIA 335 & AIA 1600 & HMI $ M$ & HMI $ Bx$ & HMI $ By$ & HMI $ Bz$ & HMI $ V$ & MSE Avg. \\
\hline
AIA 094  & 0.2114 & 0.0891 & 0.0167 & 0.0092 & 0.0310 & 0.0355 & 0.0686 & 0.0493 & 0.3354 & 0.8509 & 0.8081 & 0.3462 & 0.0258 & 0.2213 \\
AIA 131  & 0.1901 & 0.1414 & 0.0176 & 0.0082 & 0.0326 & 0.0364 & 0.0868 & 0.0519 & 0.3433 & 0.8496 & 0.8001 & 0.3469 & 0.0255 & 0.2254 \\
AIA 171  & 0.1674 & 0.0890 & 0.1219 & 0.0084 & 0.0304 & 0.0359 & 0.0778 & 0.0504 & 0.3401 & 0.8555 & 0.7982 & 0.3458 & 0.0280 & 0.2268 \\
AIA 193  & 0.1603 & 0.0879 & 0.0168 & 0.0434 & 0.0358 & 0.0370 & 0.0756 & 0.0505 & 0.3400 & 0.8550 & 0.8007 & 0.3430 & 0.0260 & 0.2209 \\
AIA 211  & 0.1657 & 0.0874 & 0.0160 & 0.0081 & 0.0608 & 0.0370 & 0.0911 & 0.0504 & 0.3454 & 0.8552 & 0.8033 & 0.3487 & 0.0270 & 0.2228 \\
AIA 304  & 0.1551 & 0.0910 & 0.0156 & 0.0083 & 0.0306 & 0.2094 & 0.0786 & 0.0509 & 0.3450 & 0.8556 & 0.8004 & 0.3511 & 0.0262 & 0.2321 \\
AIA 336  & 0.1735 & 0.0915 & 0.0160 & 0.0082 & 0.0341 & 0.0376 & 0.1624 & 0.0511 & 0.3437 & 0.8543 & 0.8031 & 0.3473 & 0.0276 & 0.2270 \\
AIA 1600 & 0.1448 & 0.0944 & 0.0186 & 0.0080 & 0.0400 & 0.0393 & 0.0819 & 0.1119 & 0.3452 & 0.8587 & 0.8028 & 0.3541 & 0.0275 & 0.2252 \\
HMI $ M$  & 0.1536 & 0.0934 & 0.0158 & 0.0075 & 0.0281 & 0.0359 & 0.0604 & 0.0523 & 0.4887 & 0.8692 & 0.8065 & 0.3843 & 0.0288 & 0.2326 \\
HMI $ {Bx}$ & 0.1664 & 0.0904 & 0.0173 & 0.0076 & 0.0317 & 0.0383 & 0.0712 & 0.0521 & 0.3695 & 0.9150 & 0.8080 & 0.4752 & 0.0278 & 0.2362 \\
HMI $ {By}$ & 0.1661 & 0.0889 & 0.0164 & 0.0075 & 0.0294 & 0.0377 & 0.0668 & 0.0515 & 0.3342 & 0.8557 & 1.2834 & 0.3421 & 0.0265 & 0.2543 \\
HMI $ {Bz}$ & 0.1616 & 0.0894 & 0.0155 & 0.0077 & 0.0305 & 0.0364 & 0.0638 & 0.0512 & 0.3548 & 0.8576 & 0.7579 & 0.5137 & 0.0263 & 0.2282 \\
HMI $ V$  & 0.1665 & 0.0885 & 0.0191 & 0.0152 & 0.0414 & 0.0421 & 0.1115 & 0.0493 & 0.3439 & 0.8542 & 0.7966 & 0.3509 & 0.9790 & 0.2968  \\ \bottomrule
\end{tabular}
}
\end{table}

\clearpage    

\begin{figure}[!b]
    \centering
    \begin{minipage}{0.32\linewidth}
        \centering
        \includegraphics[width=\linewidth]{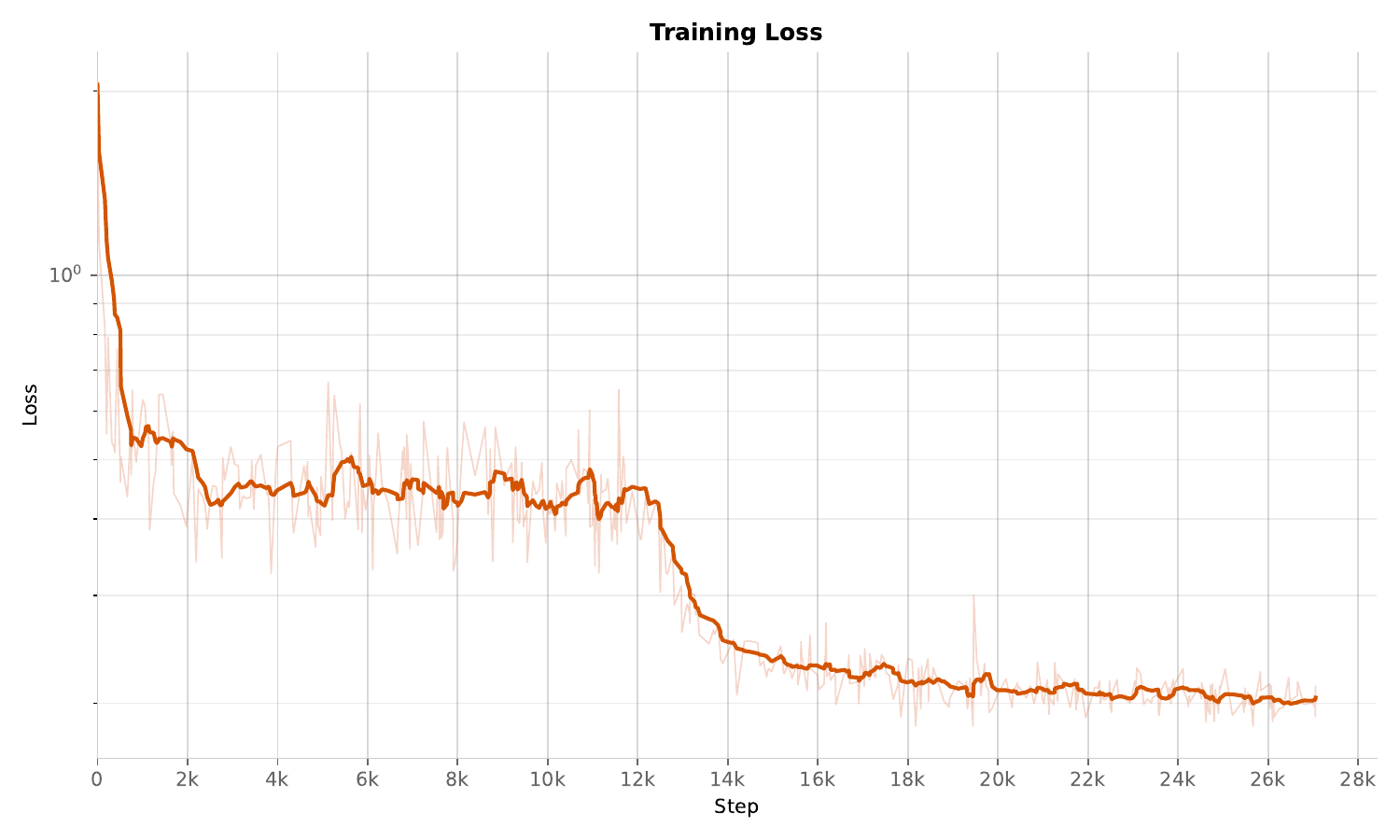}
    \end{minipage}
    \hfill
    \begin{minipage}{0.32\linewidth}
        \centering
        \includegraphics[width=\linewidth]{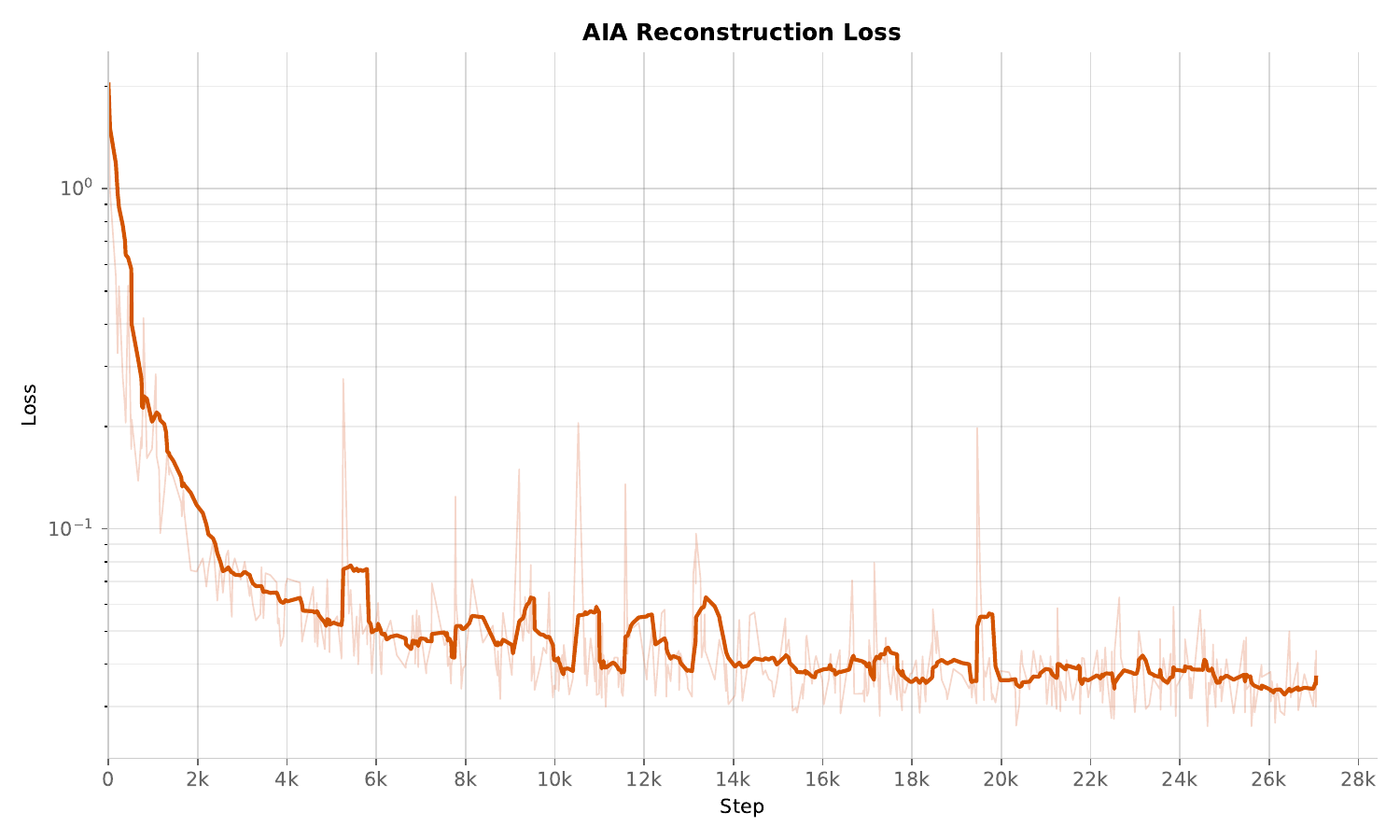}
    \end{minipage}
    \hfill
    \begin{minipage}{0.32\linewidth}
        \centering
        \includegraphics[width=\linewidth]{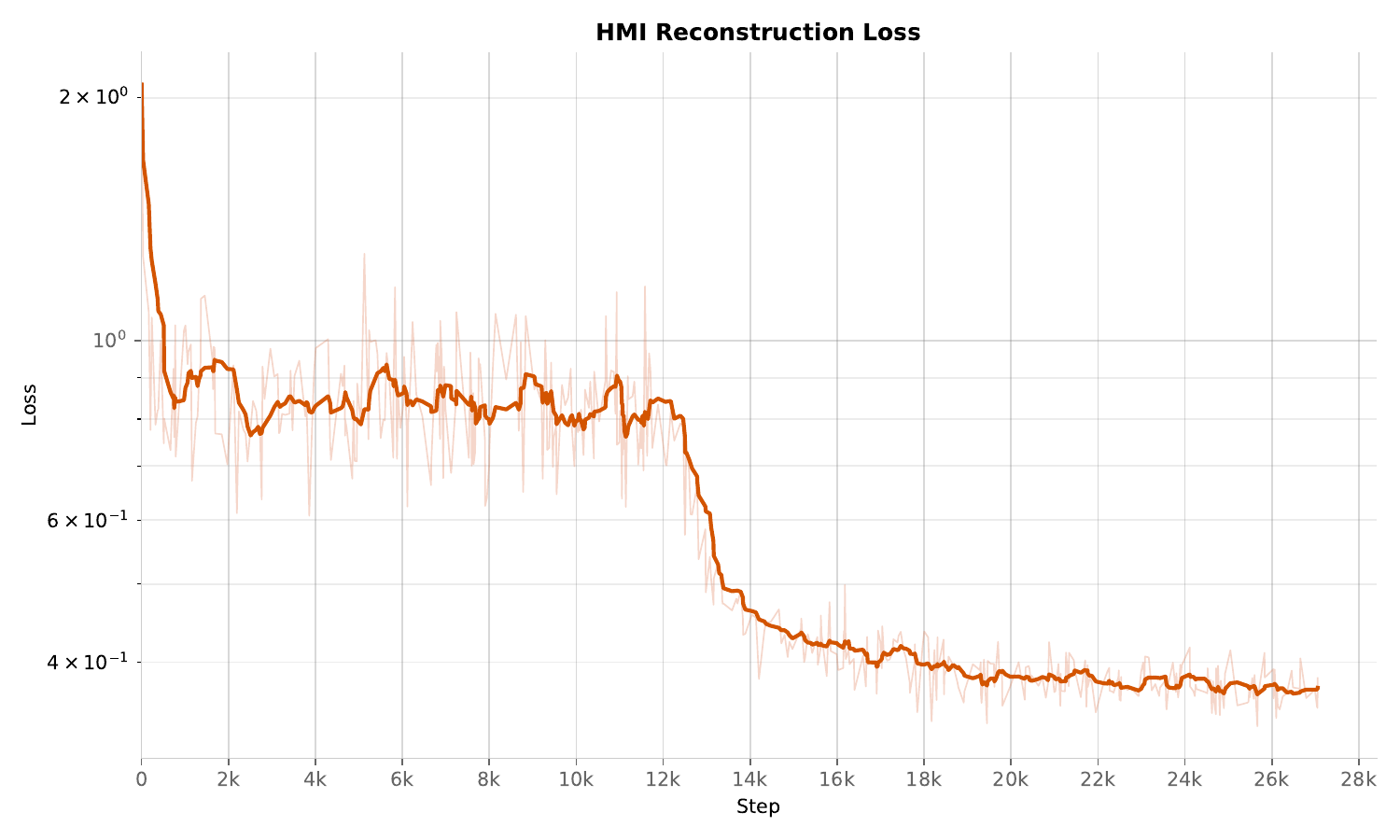}
    \end{minipage}
    \caption{The plot shows the training loss when we have two encoders instead of thirteen for every channel. Here we input the complete image without masking and channel dropping. The encoder is fixed and initialized with the weights of $13$ modality training. The decoder is swapped now with two decoders D1 and D2 where D1 produces $8$ channels of AIA (that is, the D1 output shape is ($8$, $4096$, $4096$)) and D2 produces $5$ channels of HMI (i.e., the D2 output shape is ($5$, $4096$, $4906$)).}  
\label{fig:dual_decoder}   
\end{figure}

\section{Decoder Specialization with Frozen Multi-Modal Encoders}\label{sec:appendixdecoderspeci}  

\paragraph{Motivation.}
Large multi-modal foundation models trained across many heterogeneous channels often entangle modality-specific structure inside shared decoder pathways. While this improves global representation learning, it can obscure whether the learned encoder representations are intrinsically sufficient for individual modality reconstruction, or whether performance relies on decoder-side cross-modal coupling. To probe this question, we design a controlled decoder-specialization experiment where the encoder is frozen and the decoder is restructured to explicitly separate modality families.

\paragraph{Experimental Setup.}
We begin with a foundation model trained jointly on $13$ solar modalities using a shared encoder-decoder architecture. In this experiment, the encoder is frozen and initialized with weights from the full $13$-modality training regime. Unlike the original setup, the input consists of the complete, unmasked image with no channel dropping, ensuring that all available spatial information is presented to the encoder.

The original unified decoder is replaced by two independent decoders: $D_1$ and $D_2$. Decoder $D_1$ is tasked exclusively with reconstructing the $8$ AIA 
channels and outputs tensors of shape $(8, 4096, 4096)$. Decoder $D_2$ reconstructs the $5$ HMI 
channels and outputs tensors of shape $(5, 4096, 4096)$. Both decoders are trained from scratch while the encoder remains fixed.

\paragraph{Observed Training Dynamics.} 
Figure~\ref{fig:dual_decoder} shows the training loss trajectories for the total loss, AIA reconstruction loss, and HMI reconstruction loss. A key observation is the highly non-smooth optimization behavior of the HMI decoder. For a substantial number of training steps, the HMI reconstruction loss remains nearly flat, indicating little apparent learning progress. This phase is followed by a sudden and sharp drop in loss, after which the HMI decoder converges rapidly.

In contrast, the AIA reconstruction loss decreases more gradually and smoothly throughout training, exhibiting standard optimization dynamics without abrupt transitions.

\paragraph{Interpretation of the Sudden HMI Loss Drop.}
The delayed yet abrupt improvement in HMI reconstruction is best understood as a representation alignment phenomenon rather than a numerical instability or optimizer artifact. Because the encoder is frozen, the decoder must learn to invert a fixed latent representation that was originally optimized jointly across all 13 modalities. During early training, the randomly initialized HMI decoder struggles to discover a projection that correctly isolates HMI-specific latent subspaces embedded within the shared representation.

Once the decoder parameters reach a critical alignment with the encoder's latent basis, gradients become informative and the decoder rapidly collapses to a much lower reconstruction error. This behavior is consistent with threshold-driven optimization dynamics often observed in overparameterized neural networks, where meaningful learning only begins after the model discovers an appropriate coordinate system in latent space. 

\paragraph{Why This Experiment Matters.}   
This experiment serves three purposes. First, it demonstrates that the frozen encoder learned during 13-modality training already contains sufficient information to reconstruct both AIA and HMI channels independently, without further encoder adaptation. Second, the starkly different learning dynamics between AIA and HMI highlight the asymmetric difficulty of decoding different physical modalities from a shared representation, with HMI requiring more precise latent disentanglement. Third, the results provide evidence that multi-modal foundation encoders implicitly organize modality-specific information in structured subspaces, even when trained with a unified decoder.

\paragraph{Implications for Multi-Modal Foundation Models.}
The observed phase-transition-like behavior in HMI decoding suggests that downstream task performance may be highly sensitive to decoder initialization and capacity when the encoder is frozen. This has direct implications for transfer learning and modular deployment of large multi-modal models, where specialized decoders may exhibit delayed convergence despite strong underlying representations. Importantly, the experiment confirms that specialization at the decoder level can be an effective strategy for isolating modality families without retraining expensive encoders, provided sufficient optimization time is allowed.

\textbf{Further discussion of the observed phase-transition-like behavior in HMI decoding.}  
The phase-transition-like behavior arises primarily from modality imbalance during pretraining interacting with the decoder's need to discover a specific latent subspace. The encoder is trained jointly on 8 AIA + 5 HMI channels, but AIA channels dominate both numerically (8 vs.\ 5) and in terms of cross-spectral redundancy. As a result, the shared latent representation is biased toward AIA-aligned structure.

When a fresh HMI decoder is trained on the frozen encoder, it must identify the lower-dimensional HMI-specific subspace embedded within an AIA-dominated representation. During early training, the randomly initialized decoder projects into subspaces that are largely orthogonal to the HMI-relevant directions, yielding flat loss. Once the parameters align with the correct latent basis a low-probability event in high-dimensional space that nonetheless occurs given sufficient optimization gradients become informative and the loss drops sharply. This is consistent with the ``lottery ticket'' dynamics observed in overparameterized networks, where meaningful learning begins only after the optimizer discovers a favorable coordinate system.

We also note that AIA's smooth convergence is expected under this interpretation: the AIA-dominated latent space is already approximately aligned with a random decoder initialization, so no phase transition is needed.

\section{Societal impact}\label{sec:appendisoci}        
The multi-modal heliophysics foundation model in this work has the potential to significantly advance solar astronomy and space weather science. By providing a better, fine-grained understanding of solar dynamics, our model has the potential to enable researchers to better characterize the physical processes governing the Sun's influence on the solar system. In addition, beyond scientific discovery, this research contributes to the field of Machine Learning (ML) by demonstrating the impact of processing a large set of context tokens on large-scale high-resolution image datasets.    
This technical advancement serves as a benchmark for future large-scale ML experiments involving complex multi-instrument data. The data used in this work is publicly and freely available.   

The applications of this model can streamline the operationalization of space weather forecasting, which is critical for a wide spectrum of stakeholders. Accurate predictions are essential for space agencies, satellite operators, and power grid managers to protect infrastructure and ensure astronaut safety. Industries such as aviation, maritime navigation, telecommunications, agriculture, and even tourism rely on stable space weather conditions to maintain safety and economic continuity. 
With this model, we lay the foundations for a large-scale knowledge transfer experiment for efficient downstream application development, which is a critical need for both scientific and operational tasks related to space weather.

The development of this foundation model specifically targets three persistent challenges in space weather forecasting: data sparsity, class imbalance, and multi-modal integration. High-impact solar events, such as extreme solar flares, are statistically rare, leading to a lack of training data for traditional predictive models. The proposed model’s ability to learn from diverse, multi-modal context tokens allows for more robust performance even when specific event instances are limited. While the benefits for disaster mitigation and technological resilience are clear, the deployment of such models must consider the uncertainties inherent in solar predictions. Future initiatives should focus on refining the interpretability of these large-scale models to ensure that automated space weather alerts are reliable and actionable for decision-makers worldwide.

\end{document}